\documentclass{article} 
\usepackage{iclr2027_conference,times}

\usepackage{amsmath,amsfonts,bm}

\def\eqref#1{equation~\ref{#1}}

\def\1{\bm{1}}

\DeclareMathAlphabet{\mathsfit}{\encodingdefault}{\sfdefault}{m}{sl}
\SetMathAlphabet{\mathsfit}{bold}{\encodingdefault}{\sfdefault}{bx}{n}

\usepackage{hyperref}
\hypersetup{hidelinks}
\usepackage{url}
\usepackage{booktabs}
\usepackage{multirow}
\usepackage{graphicx}
\usepackage{algorithm}
\usepackage{algpseudocode}
\usepackage{amssymb}

\title{Reusing Learned Degradation Models via \\ Counter-Degradation Guidance for \\ Diffusion Dehazing}

\author{Miso Park, Boseok Jang, Bushin Choi \& Yong-Goo Shin\thanks{Corresponding author.} \\
Department of Electronics and Information Engineering \\
Korea University, Republic of Korea \\
\texttt{\{miso419, bs\_jang0629, bs0630, ygshin92\}@korea.ac.kr}
}

\iclrfinalcopy

\begin{document}

\maketitle
\lhead{}

\begin{abstract}
Recent diffusion-based dehazing methods increasingly rely on learned haze generators to produce realistic training data for real-world restoration. However, once the restoration model has been trained, the degradation model is typically discarded, despite retaining explicit knowledge of how haze affects the diffusion prediction. We revisit this unused knowledge and propose Haze Counter-Degradation Guidance (HazeCDG), a training-free framework that reuses a pretrained haze generator to improve an already trained diffusion restorer at inference time. HazeCDG compares the pretrained haze generator with its frozen backbone at the same diffusion state, so that their prediction difference reveals how the learned haze process locally changes the diffusion prediction. It then constructs a counter-degradation reference by reversing this learned degradation change and guides the restoration prediction toward it while preserving the relative prediction offset between the restoration and degradation models. Across real-world haze benchmarks, HazeCDG substantially reduces residual haze while preserving the perceptual strengths of the original restorer, bringing DiffDehaze into the performance range of recent dedicated dehazing methods. Importantly, these gains are obtained while keeping both the degradation and restoration models frozen; HazeCDG requires no retraining, test-time parameter adaptation, or manually tuned guidance scale. Our results demonstrate that degradation models learned for data synthesis can remain valuable after training as complementary sources of inference-time knowledge for diffusion restoration. Our code is available at \url{https://github.com/KU-AIVS/HAZECDG}.
\end{abstract}

\section{Introduction}

Diffusion models have emerged as powerful generative priors for image restoration, demonstrating strong performance across denoising, deblurring, deraining, dehazing, super-resolution, and general inverse problems~\citep{kawar2022ddrm,chung2023dps,wang2023ddnm,luo2023irsde,yue2023resshift,lan2025diffdehazer}. Recent studies have further extended diffusion priors toward blind and all-in-one restoration using conditional control, pretrained generative priors, multimodal prompting, and degradation-aware representations~\citep{liu2024diffplugin,lin2024diffbir,jiang2024autodir,ai2024mperceiver,luo2025defusion,cheng2026unildiff}. However, real-world restoration remains sensitive to discrepancies between training and inference degradation distributions. This issue is particularly restrictive for real-world dehazing, where paired hazy-clean data are scarce and synthetic haze only approximates the heterogeneous degradations observed in real scenes, resulting in a substantial synthetic-to-real gap~\citep{chen2021psd,wu2023ridcp,ma2025coa,wang2025lhd,chen2025genhaze,shin2025hazeflow}. Advancing real-world dehazing therefore requires not only powerful restoration models, but also an effective understanding of haze degradation itself.

To mitigate this gap, real-world dehazing methods have explored strategies that reduce dependence on idealized synthetic supervision. PSD~\citep{chen2021psd} adapts a synthetically pretrained model to unlabeled real hazy images, while CoA~\citep{ma2025coa} compresses the model in the synthetic domain and adapts the resulting parameter space to real scenes. RIDCP~\citep{wu2023ridcp} introduces a more realistic degradation pipeline together with high-quality codebook priors. Recent studies have placed greater emphasis on degradation synthesis: HazeFlow~\citep{shin2025hazeflow} adopts non-homogeneous haze synthesis, and GenHaze~\citep{chen2025genhaze} adapts a pretrained latent diffusion model into a controllable haze generator. Of particular relevance, LHD~\citep{wang2025lhd} explicitly couples learned haze generation and restoration: its diffusion-based HazeGen (\(G_D\)) generates realistic hazy images for training the restoration model DiffDehaze (\(G_R\)).

Despite the growing role of learned haze generation, the resulting degradation model is typically discarded at inference. This separation is explicit in LHD, where \(G_D\) generates training data for \(G_R\), while test-time restoration relies on \(G_R\) alone. We therefore ask whether the degradation knowledge retained in \(G_D\) can still benefit restoration. To this end, we propose Haze Counter-Degradation Guidance (HazeCDG), which reuses the pretrained degradation model during reverse diffusion while keeping both networks fixed. HazeCDG probes how the learned haze-generation branch changes the diffusion prediction relative to its frozen backbone, revealing a local haze differential at the current restoration state. From this differential, it constructs a counter-degradation reference and derives a correction to the restoration prediction by preserving the relative prediction offset between the restoration and degradation models. The resulting correction is then introduced directly into the diffusion prediction without retraining, test-time parameter adaptation, or an additional guidance-strength hyperparameter.

We instantiate HazeCDG on the pretrained LHD framework~\citep{wang2025lhd} and evaluate it on RTTS, URHI, and Fattal. Across these real-world settings, HazeCDG consistently addresses a characteristic weakness of the pretrained \(G_R\): residual haze. The proposed guidance strengthens haze suppression while preserving the perceptual quality provided by the restoration model. This complementary effect makes the unchanged LHD restorer competitive with recent real-world dehazing methods across haze-sensitive and perceptual-quality criteria, without modifying the restoration network or updating model parameters. These results support our central hypothesis that a degradation model learned for data synthesis can retain restoration-relevant information complementary to the restoration model after training. HazeCDG therefore views learned degradation models not as disposable training components, but as reusable sources of inference-time guidance.

Our contributions are summarized as follows:
\begin{itemize}
    
\item We introduce an inference-time perspective on learned degradation models for real-world dehazing, extending their role beyond training-data synthesis to restoration guidance. We show that the degradation knowledge retained by a pretrained haze generator can complement an already trained diffusion restorer and improve haze removal while both networks remain frozen.

\item We propose Haze Counter-Degradation Guidance (HazeCDG), a training-free framework that uses a counter-degradation reference to correct the restoration prediction while preserving the restoration-degradation prediction offset. This reference is constructed through an equal-magnitude reversal of the local
prediction change induced by the learned haze-generation branch relative to its frozen backbone. Both networks remain frozen, and no retraining, test-time parameter adaptation, or manually tuned guidance scale is required.

\item We validate HazeCDG on RTTS, URHI, and Fattal and demonstrate that HazeCDG substantially strengthens the frozen DiffDehaze restorer. Our method improves haze removal over the original DiffDehaze baseline while maintaining competitive performance across multiple perceptual quality metrics.

\end{itemize}

\section{Related Work}
\subsection{Real-World Dehazing and Learned Degradation Modeling}

Single-image dehazing has progressed from hand-crafted physical priors to increasingly powerful CNN, attention, and Transformer-based restoration models~\citep{he2009darkchannel,li2017aodnet,liu2019griddehazenet,dong2020msbdn,qin2020ffa,wu2021aecr,song2023dehazeformer,qiu2023mbtaylorformer}. Despite these advances, the scarcity of paired real hazy--clean data and the resulting synthetic-to-real gap remain major obstacles to real-world generalization~\citep{shao2020domain,chen2021psd,wu2023ridcp}. Existing approaches address this gap through domain adaptation, real-image priors, unpaired learning, and parameter-efficient real-domain adaptation~\citep{shao2020domain,chen2021psd,liu2022tttdehaze,wu2023ridcp,lan2025diffdehazer,fu2025ipcdehaze,ma2025coa,zhang2026bilalora}. A complementary direction instead improves the degradation distribution itself, using diffusion-based multi-degradation synthesis~\citep{rajagopalan2025gendeg}, controllable haze generation~\citep{chen2025genhaze}, non-homogeneous haze synthesis~\citep{shin2025hazeflow}, or a dedicated haze generator paired with a diffusion restorer~\citep{wang2025lhd}. While these approaches primarily improve the restoration model or the degradation distribution used for training, HazeCDG instead asks whether knowledge retained in a pretrained degradation model can remain useful after training, directly reusing \(G_D\) to guide the frozen \(G_R\) at inference.

\subsection{Inference-Time Adaptation and Diffusion Guidance}

Another line of work improves restoration by exploiting degradation information during inference. Test-time dehazing adapts restoration parameters to individual test observations using self-supervision~\citep{liu2022tttdehaze}, while TAO~\citep{gou2024tao} introduces a test-time degradation adapter for previously unseen corruptions. Among adaptation-based approaches, DCTTA~\citep{tang2026dctta} employs a diffusion-based re-degradation generator to construct pseudo degraded--clean pairs and selectively updates degradation-sensitive restoration parameters. HazeCDG differs from these methods in that both \(G_R\) and \(G_D\) remain fixed; degradation knowledge affects only the reverse diffusion trajectory rather than model parameters.

A related family of diffusion methods incorporates degradation or observation information directly into sampling~\citep{kawar2022ddrm,chung2023dps,wang2023ddnm,zhu2023diffpir}. BlindDPS~\citep{chung2023blinddps} extends this paradigm to blind inverse problems by introducing a separate diffusion prior for the forward operator and jointly estimating the unknown operator and image. More recent approaches improve posterior sampling through frequency-aware measurement guidance~\citep{thaker2025fgps} or decoupled noise-annealing trajectories~\citep{zhang2025daps}. For real-world dehazing, FreeDehaze~\citep{wu2026freedehaze} exploits haze representations internalized by a pretrained diffusion model and constrains denoising using a pseudo-clean reference within a PCA-based haze subspace. In contrast, HazeCDG neither estimates an unknown degradation operator nor derives guidance solely from generic diffusion representations. It reuses the task-specific \(G_D\) learned for haze generation, isolates the local haze-induced prediction change relative to its frozen backbone, and constructs a counter-degradation reference while preserving the relative prediction offset established by \(G_R\). Thus, HazeCDG connects learned degradation modeling with training-free diffusion guidance while leaving both pretrained networks unchanged.


\section{Proposed Method}
\label{sec:method}

\subsection{Haze Differential Sensing}
\label{sec:haze_differential}

We instantiate HazeCDG on the pretrained LHD framework~\citep{wang2025lhd}, using its degradation model \(G_D\) and restoration model \(G_R\). Both models are built on the same frozen latent-diffusion backbone and operate in a common noise-prediction space, which allows \(G_D\) to be queried directly at intermediate states of the restoration trajectory. Our key observation is that the learned haze-generation branch of \(G_D\) provides a direct way to measure how the degradation model locally alters the underlying diffusion prediction.

In \(G_D\), haze generation is modeled by a trainable IRControlNet branch attached to the frozen latent-diffusion backbone~\citep{wang2025lhd,lin2024diffbir,rombach2022ldm}. LHD trains this branch using both synthetic hazy-clean pairs and real hazy images; for the latter, the clean-image condition is removed (\(c_{\mathrm{img}}=0\)) while the haze text condition is retained~\citep{wang2025lhd}. This image-unconditional training allows the learned degradation response to be queried at test time without access to the unknown clean image.

At reverse step \(t\), let \(\mathbf{x}_t\) denote the current noisy latent along the restoration trajectory. To isolate the effect learned by the degradation branch, we evaluate \(G_D\) twice at the same \(\mathbf{x}_t\), timestep, and haze text condition, changing only whether the learned IRControlNet contribution is included. Without the IRControlNet residuals, the frozen latent-diffusion backbone produces a reference prediction, denoted by \(\epsilon_{\mathrm{base}}(\mathbf{x}_t,t)\). Activating the trained degradation branch yields \(\epsilon_D(\mathbf{x}_t,t)\). Because the two evaluations differ only by the contribution of the learned haze-generation branch, we define
\begin{equation}
\mathbf{g}_t = \epsilon_D(\mathbf{x}_t,t) - \epsilon_{\mathrm{base}}(\mathbf{x}_t,t).
\label{eq:haze_differential}
\end{equation}
We call \(\mathbf{g}_t\) the \emph{haze differential}. Rather than treating it as a physical haze vector, we interpret \(\mathbf{g}_t\) as the local change in diffusion prediction induced by the branch learned for haze generation. Under the standard diffusion score parameterization, this differential directly corresponds to the degradation-induced change in the local score field; a formal derivation is provided in Appendix~\ref{app:haze_score_interpretation}.


\begin{figure*}[t]
\centering
\includegraphics[width=1.0\linewidth]{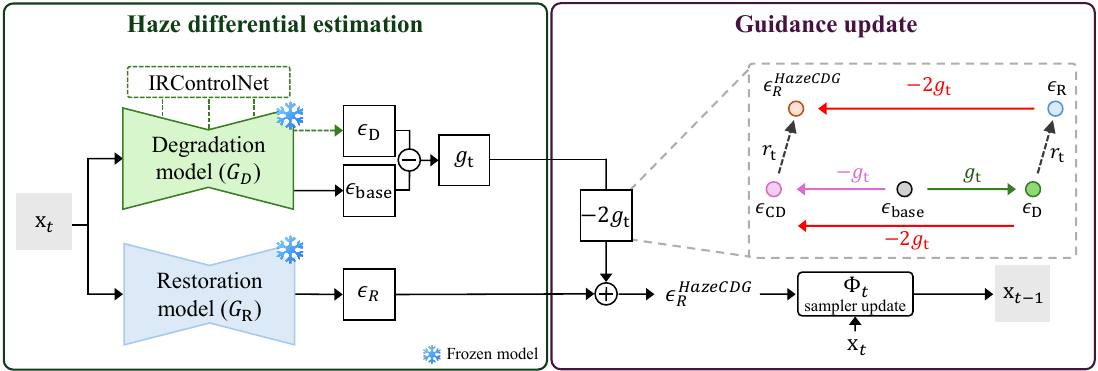}
\vspace{-5mm}
\caption{In its dense formulation, HazeCDG reuses a pretrained haze generator to isolate the haze differential $g_t$ relative to its frozen backbone.
Reversing this differential defines a counter-degradation reference; preserving the restoration--degradation prediction offset then yields $\epsilon_R^{\mathrm{HazeCDG}} = \epsilon_R - 2g_t$.
The guided prediction is passed to the unchanged sampler, with all model parameters kept frozen.
}

\label{fig:fig1}
\end{figure*}

\subsection{Counter-Degradation Guidance}
\label{sec:counter_degradation}

The haze differential $\mathbf{g}_t$ describes how the learned degradation branch locally changes the diffusion prediction at the current restoration
state. This provides not only a degradation direction, but also its observed prediction-space displacement. We therefore obtain a counter-degradation reference by reversing this displacement while preserving its magnitude:
\begin{equation}
    \epsilon_{\mathrm{CD}}(\mathbf{x}_t,t)
    =
    \epsilon_{\mathrm{base}}(\mathbf{x}_t,t)
    -
    \mathbf{g}_t.
    \label{eq:counter_degradation_reference}
\end{equation}
Here, $\epsilon_{\mathrm{CD}}$ serves as a parameter-free reference
for guiding restoration, obtained by reversing the local prediction
change induced by the learned haze-generation branch.
It is not assumed to equal the unknown clean prediction.

Directly replacing $\epsilon_R$ with $\epsilon_{\mathrm{CD}}$ is undesirable
because this reference is constructed from the degradation model and does
not account for the prediction already formed by $G_R$.
To incorporate the reference without discarding that prediction, we express
$\epsilon_R$ relative to $\epsilon_D$ as
$\epsilon_R = \epsilon_D + \mathbf{r}_t$,
where $\mathbf{r}_t$ denotes the relative prediction offset between
the restoration and degradation models evaluated at the same
$\mathbf{x}_t$ and timestep.
The haze differential characterizes the change induced by the degradation
branch relative to its frozen backbone, rather than the difference between
the restoration and degradation predictions.
Therefore, it provides the basis for changing the degradation reference,
but does not prescribe a corresponding change to $\mathbf{r}_t$.
We accordingly adopt a correction that replaces $\epsilon_D$ with
$\epsilon_{\mathrm{CD}}$ while retaining $\mathbf{r}_t$.
In this way, the reference displacement is transferred to the restoration
prediction instead of replacing it with the counter-degradation reference:
\begin{equation}
    \mathbf{r}_t
    =
    \epsilon_R(\mathbf{x}_t,t)
    -
    \epsilon_D(\mathbf{x}_t,t)
    =
    \epsilon_R^{\mathrm{HazeCDG}}(\mathbf{x}_t,t)
    -
    \epsilon_{\mathrm{CD}}(\mathbf{x}_t,t).
    \label{eq:relative_prediction_offset}
\end{equation}

Using $\epsilon_D=\epsilon_{\mathrm{base}}+\mathbf{g}_t$ together with
Eq.~\ref{eq:counter_degradation_reference}, the reference displacement
$\epsilon_{\mathrm{CD}}-\epsilon_D$ is $-2\mathbf{g}_t$.
Applying this change while preserving Eq.~\ref{eq:relative_prediction_offset} gives
\begin{equation}
    \epsilon_R^{\mathrm{HazeCDG}}(\mathbf{x}_t,t)
    =
    \epsilon_R(\mathbf{x}_t,t)
    -
    2\mathbf{g}_t.
    \label{eq:counter_degradation_guidance}
\end{equation}
The factor of two is therefore not introduced as a tunable guidance strength.
It follows from replacing the degradation reference
$\epsilon_{\mathrm{base}}+\mathbf{g}_t$ by its equal-magnitude
counter-degradation counterpart
$\epsilon_{\mathrm{base}}-\mathbf{g}_t$, while keeping the relative prediction
offset of the restoration model unchanged.


\begin{algorithm}[t]
\caption{Haze Counter-Degradation Guidance (HazeCDG)}
\label{alg:hazecdg}
\begin{algorithmic}[1]

\Require
Frozen restoration model $G_R$;
frozen degradation model $G_D$;
initial noisy latent $\mathbf{x}_T$;
reverse timesteps $\mathcal{T}$;
sensing anchors $\mathcal{A}\subseteq\mathcal{T}$,
$|\mathcal{A}|=K$;
original sampler update operator $\Phi_t$;
restoration condition $c_R$;
haze condition $c_D$

\Ensure Restored latent $\mathbf{x}_0$

\State Initialize $a_{\mathrm{last}}\gets\varnothing$ and
$\mathbf{g}_{\varnothing}\gets\mathbf{0}$

\For{each reverse step $t\in\mathcal{T}$ in sampling order}

    \State $\epsilon_R
    \gets G_R(\mathbf{x}_t,t,c_R)$

    \If{$t\in\mathcal{A}$}

        \State $\epsilon_{\mathrm{base}}
        \gets G_D(\mathbf{x}_t,t,c_D;\text{branch off})$

        \State $\epsilon_D
        \gets G_D(\mathbf{x}_t,t,c_D;\text{branch on})$

        \State $\mathbf{g}_t
        \gets \epsilon_D-\epsilon_{\mathrm{base}}$
        \Comment{update haze differential}

        \State $a_{\mathrm{last}}\gets t$

    \EndIf

    \State $a(t)\gets a_{\mathrm{last}}$
    \Comment{most recent sensing anchor}

    \State $\epsilon_R^{\mathrm{HazeCDG}}
    \gets \epsilon_R-2\mathbf{g}_{a(t)}$
    \Comment{counter-degradation guidance}

    \State $\mathbf{x}_{t-1}
    \gets \Phi_t\bigl(
        \mathbf{x}_t,\epsilon_R^{\mathrm{HazeCDG}}
    \bigr)$
    \Comment{original sampler update}

\EndFor

\State \Return $\mathbf{x}_0$

\end{algorithmic}
\end{algorithm}


\subsection{Sparse Degradation Sensing with Causal Guidance Reuse}
\label{sec:sparse_guidance}

Applying HazeCDG at every reverse-diffusion step requires repeatedly
evaluating \(G_D\) and its frozen diffusion backbone. To reduce this cost, we select \(K\) fixed sensing anchors along the reverse trajectory. For the 50-step sampler, we use a deterministic nested hierarchy of sensing schedules, \(A_5 \subset A_{10} \subset A_{25} \subset A_{50}\), so that increasing \(K\) only adds new sensing anchors while preserving those used at smaller sensing budgets. At each
anchor \(a\), we evaluate the current restoration state and recompute the
haze differential
\(\mathbf{g}_a=\epsilon_D-\epsilon_{\mathrm{base}}\)
as described in Section~\ref{sec:haze_differential}. Between consecutive
anchors, \(G_D\) is not evaluated again; instead, the most recently sensed
haze differential is reused.

Specifically, let \(a(t)\) denote the most recent sensing anchor at reverse
step \(t\). Sparse HazeCDG uses
\begin{equation}
\epsilon_R^{\mathrm{HazeCDG}}(\mathbf{x}_t,t)
=
\epsilon_R(\mathbf{x}_t,t)
-
2\mathbf{g}_{a(t)}.
\label{eq:sparse_guidance}
\end{equation}
Thus, the degradation information is refreshed only at the \(K\) sensing
anchors and causally reused between them in noise-prediction space. When
\(K=T\), every reverse step is an anchor, so \(a(t)=t\) and
Eq.~\ref{eq:sparse_guidance} reduces exactly to dense HazeCDG.
Algorithm~\ref{alg:hazecdg} summarizes the complete inference procedure.


\section{Experiments}
\subsection{Experimental Setup}
\label{sec:exp_setup}

\paragraph{Datasets.}
Following the evaluation protocols of LHD~\citep{wang2025lhd} and recent real-world dehazing studies such as BiLaLoRA~\citep{zhang2026bilalora}, we evaluate HazeCDG on three widely used real-world haze benchmarks: RTTS, URHI, and Fattal. RTTS~\citep{li2019reside} contains 4,322 real hazy images and serves as our primary evaluation set. For URHI, we use a fixed subset of 150 images, consistent with the evaluation scale adopted in prior work. We further evaluate on the 31-image Fattal real-haze dataset~\citep{fattal2014colorlines}. These benchmarks collectively cover diverse real-world haze conditions and allow us to evaluate HazeCDG without relying on synthetic hazy--clean pairs.

\paragraph{Evaluation metrics.}
Because these real-world datasets do not provide paired haze-free references, we evaluate restoration performance using no-reference criteria. We report FADE~\citep{choi2015fade} as a haze-specific measure, together with Q-Align~\citep{wu2024qalign}, CLIPIQA~\citep{wang2023clipiqa}, MUSIQ~\citep{ke2021musiq}, and BRISQUE~\citep{mittal2012brisque} as complementary perceptual-quality measures. All methods are evaluated using the same metric implementations and the same set of input images. Reporting multiple no-reference criteria is particularly important in real-world dehazing, where improvement in a haze-specific score does not necessarily imply improved perceptual quality or naturalness.

\paragraph{Implementation details.}
We implement HazeCDG using the official LHD codebase and pretrained checkpoints~\citep{wang2025lhd}, keeping both models frozen. For DiffDehaze, we use the standard 50-step spaced sampler.
HazeCDG is applied immediately after the DiffDehaze noise prediction:
we replace $\epsilon_R$ with $\epsilon_R - 2\mathbf{g}_{a(t)}$,
following the sensing and reuse procedure in Section~3.3,
before applying the unchanged sampler update.
For degradation sensing, we use the haze prompt
``hazy, foggy, misty, obscure, smoggy.'' and evaluate
$K\in\{5,10,25,50\}$ sensing anchors.
DiffDehaze runs with and without HazeCDG use identical input images,
restoration checkpoints, preprocessing, sampler settings, and
output-resolution handling. All baseline and HazeCDG runs otherwise use identical inputs, preprocessing, checkpoints, sampler settings, and output-resolution handling. All inference experiments are conducted on a single NVIDIA RTX PRO 6000 GPU.

\begin{table}[t]
\centering
\setlength{\belowcaptionskip}{4pt}
\caption{
Effect of HazeCDG on frozen DiffDehaze and DOD on RTTS.
Panel (a) varies the sensing budget \(K\) for DiffDehaze, while Panel (b) evaluates the one-step application to DOD.
\textbf{Bold} denotes the best result within each backbone.
}
\label{tab:frozen_restorers}

\small
\setlength{\tabcolsep}{5pt}
\renewcommand{\arraystretch}{1.03}

\begin{tabular}{llccccc}

\toprule
\multicolumn{7}{l}{\textbf{(a) DiffDehaze (CVPR 2025)}} \\
\midrule
Dataset & Setting
& FADE$\downarrow$
& Q-Align$\uparrow$
& CLIPIQA$\uparrow$
& MUSIQ$\uparrow$
& BRISQUE$\downarrow$ \\
\midrule

\multirow{5}{*}{RTTS}
& Baseline
& 1.135
& 3.592
& 0.416
& \textbf{64.609}
& 24.290 \\

\cmidrule(lr){2-7}

& + HazeCDG (\(K=5\))
& \textbf{0.597}
& \textbf{3.691}
& 0.505
& 64.589
& \textbf{20.758} \\

& + HazeCDG (\(K=10\))
& 0.610
& 3.683
& \textbf{0.510}
& 64.342
& 21.479 \\

& + HazeCDG (\(K=25\))
& 0.626
& 3.661
& 0.509
& 63.936
& 22.021 \\

& + HazeCDG (\(K=50\))
& 0.626
& 3.651
& 0.509
& 63.812
& 22.125 \\

\midrule
\multicolumn{7}{l}{\textbf{(b) DOD (AAAI 2026)}} \\
\midrule
Dataset & Setting
& FADE$\downarrow$
& Q-Align$\uparrow$
& CLIPIQA$\uparrow$
& MUSIQ$\uparrow$
& BRISQUE$\downarrow$ \\
\midrule

\multirow{2}{*}{RTTS}
& Baseline
& 1.508
& \textbf{3.109}
& 0.393
& \textbf{53.544}
& \textbf{35.776} \\

\cmidrule(lr){2-7}

& + HazeCDG (K = 1)
& \textbf{1.144}
& 3.074
& \textbf{0.417}
& 51.858
& 36.963 \\

\bottomrule
\end{tabular}
\end{table}


\subsection{Effect of HazeCDG on Frozen Diffusion Restorers}
\label{sec:frozen_restorer}

We first evaluate HazeCDG on the pretrained DiffDehaze restorer from LHD~\citep{wang2025lhd}, while keeping all model parameters fixed. As shown in Table~\ref{tab:frozen_restorers}, HazeCDG substantially reduces FADE on RTTS across all sensing budgets, indicating that the degradation guidance consistently suppresses residual haze in the restored images. Importantly, this gain is accompanied by improvements in Q-Align,
CLIPIQA, and BRISQUE. Across $K\in\{5,10,25,50\}$, these improvements are broadly comparable. Increasing the sensing budget requires additional degradation-model evaluations and higher inference time (Table~4), without providing consistent additional improvements in restoration quality. We therefore adopt $K=5$, the smallest tested sensing budget,
as the default configuration in subsequent DiffDehaze experiments
to retain these restoration benefits while achieving the shortest
inference time among the evaluated HazeCDG variants. Similar improvements in FADE, Q-Align, and CLIPIQA are observed on URHI and Fattal dataset, with complete results reported in Appendix~\ref{app:additional_realworld_results}.

We additionally conduct a feasibility study with
DOD~\citep{tang2026dod} to examine whether HazeCDG can be applied
to another pretrained diffusion restorer. DOD performs restoration in a single diffusion step and is trained independently of LHD without using HazeGen-generated images. With both DOD and $G_D$ frozen, HazeCDG with a single
degradation-sensing operation ($K=1$) reduces FADE on RTTS
(Table~\ref{tab:frozen_restorers}). These results suggest that the degradation cue learned by $G_D$ can improve haze suppression in this one-step restorer.
Interestingly, CLIPIQA also improves, while the remaining perceptual-quality metrics show modest decreases, suggesting that further calibration may help preserve perceptual quality when transferring HazeCDG to one-step restorers. Future work will explore this direction and further broaden HazeCDG's applicability to other diffusion restorers.
Details of the schedule-normalized one-step implementation
are provided in Appendix~\ref{app:experimental_details}.

\begin{table}[t]
\centering
\setlength{\belowcaptionskip}{6pt}
\caption{
Comparison with recent real-world dehazing methods on RTTS.
DCTTA applies test-time adaptation to the same DiffDehaze backbone, whereas HazeCDG keeps all model parameters fixed.
Methods are grouped into non-diffusion and diffusion-based approaches.
Best and second-best results are shown in \textbf{bold} and \underline{underline}, respectively.
}
\label{tab:real_world_comparison}

\small
\setlength{\tabcolsep}{5pt}
\renewcommand{\arraystretch}{1.03}

\begin{tabular}{clccccc}
\toprule
& Method
& FADE$\downarrow$
& Q-Align$\uparrow$
& CLIPIQA$\uparrow$
& MUSIQ$\uparrow$
& BRISQUE$\downarrow$ \\
\midrule

\multirow{5}{*}{\rotatebox[origin=c]{90}{\textbf{Non-Diff}}}
& HazeFlow (ICCV'25)
& \textbf{0.582}
& 3.369
& \underline{0.437}
& 63.923
& \underline{23.176} \\

& CoA (CVPR'25)
& 0.859
& 3.076
& 0.349
& 53.425
& 30.244 \\

& PDDA (TIP'26)
& 0.735
& 3.338
& 0.370
& 59.721
& 28.479 \\

& BiLaLoRA (CVPR'26)
& 0.752
& 3.470
& 0.396
& 61.773
& 25.067 \\

& DehazeSB (ICCV'25)
& 0.824
& 3.030
& 0.345
& 59.552
& 23.553 \\

\midrule
\multirow{4}{*}{\rotatebox[origin=c]{90}{\textbf{Diff}}}

& HNDiff (ECCV'26)
& 0.699
& 2.933
& 0.377
& 56.717
& 35.750 \\

& DiffDehaze (CVPR'25)
& 1.135
& 3.592
& 0.416
& \underline{64.609}
& 24.290 \\

& DiffDehaze + DCTTA (CVPR'26)
& 1.170
& \underline{3.614}
& 0.427
& \textbf{65.016}
& 23.541 \\

& \textbf{DiffDehaze + HazeCDG (Ours)}
& \underline{0.597}
& \textbf{3.691}
& \textbf{0.505}
& 64.589
& \textbf{20.758} \\

\bottomrule
\end{tabular}
\end{table}

\subsection{Comparison with Recent Real-World Dehazing Methods}
\label{sec:main_comparison}

We compare HazeCDG with recent real-world dehazing methods, including HazeFlow~\citep{shin2025hazeflow}, CoA~\citep{ma2025coa}, DehazeSB~\citep{lan2025dehazesb}, HNDiff~\citep{he2026hndiff}, PDDA~\citep{zhang2026pdda}, and BiLaLoRA~\citep{zhang2026bilalora}. We also include DCTTA~\citep{tang2026dctta}, a test-time adaptation method applied to the same DiffDehaze backbone. Although not specialized for dehazing, DCTTA provides a relevant post-training comparison because it also improves a pretrained restoration model at inference time. Table~\ref{tab:real_world_comparison} reports results on RTTS using the default sparse HazeCDG configuration from Section~\ref{sec:frozen_restorer}. Results on URHI and Fattal are provided in Appendix~\ref{app:additional_realworld_results}.

The results show that HazeCDG substantially improves the competitive position of the pretrained DiffDehaze restorer. DiffDehaze already provides strong perceptual quality, but its high FADE indicates residual haze in real scenes. The unchanged DiffDehaze backbone becomes competitive with recent real-world dehazing methods across both haze-sensitive and perceptual-quality criteria by reusing the degradation knowledge retained in \(G_D\). These results suggest that HazeCDG addresses the residual-haze
tendency while preserving the perceptual strengths of \(G_R\). Similar improvements are observed on URHI and Fattal in Appendix~\ref{app:additional_realworld_results}.

The comparison with DCTTA further distinguishes HazeCDG from inference-time adaptation. DCTTA improves the pretrained restorer through test-time optimization of degradation-sensitive parameters, but provides limited correction of the residual-haze tendency inherited from DiffDehaze. HazeCDG instead keeps both \(G_R\) and \(G_D\) fixed and introduces the learned counter-degradation cue directly into the diffusion prediction. Its gains therefore come from reusing complementary degradation knowledge rather than adapting the restoration model to each test instance, without test-time parameter updates or an additional optimization stage.

\subsection{Ablation Study}
\label{sec:ablation}

\paragraph{Degradation neutralization vs. counter-degradation.}
Our formulation distinguishes between \emph{canceling} the learned degradation
effect and explicitly \emph{reversing} it.
The original DiffDehaze prediction is $\epsilon_R$.
Subtracting the haze differential once,
$\epsilon_R-\mathbf{g}_t$, moves the degradation reference
$\epsilon_D=\epsilon_{\mathrm{base}}+\mathbf{g}_t$
back to $\epsilon_{\mathrm{base}}$; we refer to this as
\emph{degradation neutralization}.
HazeCDG instead replaces the degradation reference with its
counter-degradation counterpart while preserving the relative prediction
offset, yielding $\epsilon_R-2\mathbf{g}_t$.
This comparison tests whether degradation neutralization is sufficient or
whether counter-degradation provides additional benefit.

\begin{table}[t]
\centering
\setlength{\belowcaptionskip}{6pt}
\caption{
Ablation of degradation neutralization and counter-degradation guidance.
Best results for each dataset and metric are shown in bold.
}
\label{tab:neutralization_counter}
\setlength{\tabcolsep}{4.0pt}
\begin{tabular}{lllccccc}
\toprule
Dataset & Method & Prediction
& FADE$\downarrow$
& Q-Align$\uparrow$
& CLIPIQA$\uparrow$
& MUSIQ$\uparrow$
& BRISQUE$\downarrow$ \\
\midrule

\multirow{3}{*}{RTTS}
& DiffDehaze
& $\epsilon_R$
& 1.135 & 3.592 & 0.416 & 64.609 & 24.290 \\

& Neutralization
& $\epsilon_R-\mathbf{g}_t$
& 0.855 & 3.672 & 0.460 & \textbf{65.124} & 22.377 \\

& \textbf{HazeCDG}
& $\epsilon_R-2\mathbf{g}_t$
& \textbf{0.597}
& \textbf{3.691}
& \textbf{0.505}
& 64.589
& \textbf{20.758} \\
\midrule

\multirow{3}{*}{URHI}
& DiffDehaze
& $\epsilon_R$
& 1.293 & 3.743 & 0.470 & 65.938 & 24.193 \\

& Neutralization
& $\epsilon_R-\mathbf{g}_t$
& 1.012 & 3.833 & 0.514 & \textbf{66.258} & 21.910 \\

& \textbf{HazeCDG}
& $\epsilon_R-2\mathbf{g}_t$
& \textbf{0.736}
& \textbf{3.844}
& \textbf{0.552}
& 65.806
& \textbf{20.141} \\
\midrule

\multirow{3}{*}{Fattal}
& DiffDehaze
& $\epsilon_R$
& 0.636 & 4.006 & 0.551 & 68.419 & \textbf{21.090} \\

& Neutralization
& $\epsilon_R-\mathbf{g}_t$
& 0.492 & 4.166 & 0.599 & \textbf{69.066} & 21.922 \\

& \textbf{HazeCDG}
& $\epsilon_R-2\mathbf{g}_t$
& \textbf{0.372}
& \textbf{4.211}
& \textbf{0.632}
& 68.770
& 21.858 \\
\bottomrule
\end{tabular}
\end{table}

Table 3 shows progressive improvements in FADE, Q-Align, and CLIPIQA
from DiffDehaze to degradation neutralization and counter-degradation
guidance across all three datasets.
These results support the usefulness of $\mathbf{g}_t$ as a
degradation-aware signal and show that counter-degradation provides
additional haze-removal benefits over neutralization. The less uniform trends in the remaining
no-reference metrics suggest that HazeCDG acts as degradation-specific
guidance rather than generic perceptual enhancement.

\paragraph{Computational Efficiency of Sparse HazeCDG.}
Sparse HazeCDG reuses previously sensed degradation information instead of
evaluating $G_D$ at every reverse step. Thus, the sensing budget \(K\) controls the additional computation
without changing the restoration network or the underlying 50-step sampler. Table~\ref{tab:sparse_efficiency} shows that the default $K=5$ setting remains close to the DiffDehaze inference cost, while increasing $K$ mainly increases
runtime through additional degradation-model evaluations. Peak memory remains
unchanged across HazeCDG configurations because the same frozen models are
used regardless of sensing frequency. Compared with DCTTA~\citep{tang2026dctta},
which performs test-time parameter updates, HazeCDG requires only forward
evaluations of frozen models and therefore incurs substantially lower runtime
and memory overhead.


\subsection{Qualitative Comparison}
\label{sec:qualitative}

\begin{figure*}[t]
\centering
\includegraphics[width=1.0\linewidth]{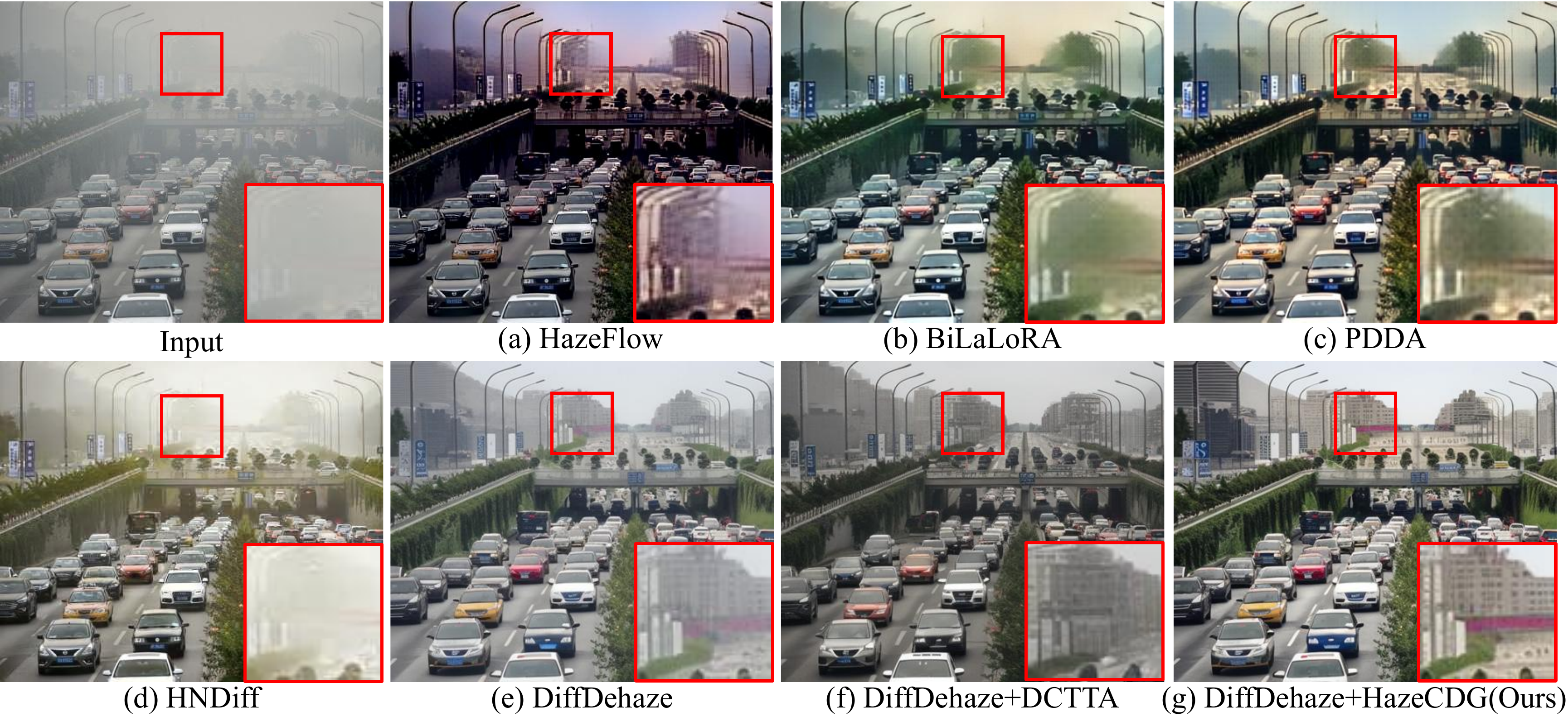}
\vspace{-14pt}
\caption{Visual comparisons on the RTTS dataset~\citep{li2019reside}. (a)-(g) present the outputs of HazeFlow, BiLaLoRA, PDDA, HNDiff, DiffDehaze, DiffDehaze with DCTTA, and DiffDehaze with HazeCDG, respectively.
Red boxes indicate the regions magnified in the insets.}
\label{fig:fig2}
\vspace{-5pt}
\end{figure*}

Figure~\ref{fig:fig2} compares HazeCDG with HazeFlow~\citep{shin2025hazeflow}
BiLaLoRA~\citep{zhang2026bilalora},
PDDA~\citep{zhang2026pdda}, HNDiff~\citep{he2026hndiff},
DCTTA~\citep{tang2026dctta}, and the original
DiffDehaze~\citep{wang2025lhd} on a representative real-world hazy scene.
Despite improving visibility, the compared methods still suffer from residual haze in distant regions, which obscures fine scene details. For example, DiffDehaze preserves the overall scene structure and appearance, but noticeable residual haze remains in the magnified distant region.

Compared with these methods, HazeCDG removes residual haze more effectively while retaining the overall scene structure and appearance. The resulting restoration reveals clearer details in distant regions that remain partially obscured in the other outputs. These observations are consistent with the quantitative results in Section 4.3 and support the effectiveness of reusing learned degradation knowledge to improve haze-removal performance in pretrained diffusion restorers. Additional qualitative comparisons on
RTTS, URHI, and Fattal dataset are provided in Appendix~\ref{app:qualitative_results}.

\begin{table}[t]
\centering
\setlength{\belowcaptionskip}{6pt}
\caption{
Runtime and peak GPU memory on RTTS.
Relative runtime is normalized by DiffDehaze.
}
\label{tab:sparse_efficiency}

\small
\setlength{\tabcolsep}{5pt}
\renewcommand{\arraystretch}{1.03}

\begin{tabular}{lcccc}
\toprule
Method
& Param. update
& Time (s/img)$\downarrow$
& Relative
& Peak mem. (GiB)$\downarrow$ \\
\midrule

DiffDehaze
& No
& 3.378
& $1.00\times$
& 8.370 \\

\midrule

HazeCDG (\(K=5\), default)
& No
& 3.954
& $1.17\times$
& 9.732 \\

HazeCDG (\(K=10\))
& No
& 4.542
& $1.34\times$
& 9.732 \\

HazeCDG (\(K=25\))
& No
& 6.093
& $1.80\times$
& 9.732 \\

HazeCDG (\(K=50\))
& No
& 8.556
& $2.53\times$
& 9.732 \\

\midrule

DCTTA
& Yes
& 16.033
& $4.75\times$
& 14.418 \\

\bottomrule
\end{tabular}
\end{table}

\section{Limitations and Future Work}
\label{sec:limitations}

Our current study focuses on real-world dehazing. We choose dehazing as a particularly challenging testbed because the gap between synthetic and real haze is substantial, making learned degradation models especially important for constructing realistic training data and, consequently, a natural setting for studying whether their knowledge remains useful after training. While the successful transfer from the original LHD pipeline to an independently trained one-step diffusion restorer provides initial evidence that HazeCDG is not tied to a specific restoration architecture or sampling process, our experiments do not yet establish its effectiveness beyond haze degradation. An important direction for future work is therefore to extend the counter-degradation principle to other restoration problems, such as denoising, deblurring, deraining, and low-light enhancement. We are also interested in applying HazeCDG-style degradation reuse
to recent all-in-one restoration models, where multiple degradation
types are handled within a single model and the relevant degradation
cue must be identified dynamically at inference time.
Finally, since HazeCDG complements rather than replaces the restorer,
we will investigate whether stronger restoration backbones can yield
further gains under the same guidance principle.

\section{Conclusion}

We introduced Haze Counter-Degradation Guidance (HazeCDG), a training-free
framework that reuses degradation knowledge retained by a pretrained haze
generator to improve diffusion dehazing at inference time. HazeCDG identifies
the local prediction change induced by the learned degradation model,
constructs its counter-degradation counterpart, and guides the restoration
prediction while preserving the relative prediction offset between the
restoration and degradation models, without retraining or test-time parameter
adaptation. Across real-world haze benchmarks, this simple reuse of
degradation knowledge substantially alleviates residual haze while preserving
the perceptual strengths of the pretrained restorer, bringing the frozen
DiffDehaze model into the performance range of recent dedicated dehazing
methods. Its effectiveness on the independently trained one-step DOD model
provides further evidence that the learned degradation cue can remain useful
beyond the restoration pipeline for which it was originally developed. These
results show that degradation models learned for data synthesis need not be
discarded after training, but can serve as complementary sources of
inference-time guidance for pretrained diffusion restoration.

\subsection*{AI use statement}

We used generative AI tools to assist with writing and polishing the manuscript, including checking grammar, refining wording and sentence structure, and improving contextual consistency and coherence. We also used these tools to help check for missing punctuation and issues in mathematical expressions. All AI-assisted text was reviewed and revised by the authors, who take full responsibility for the final content of the manuscript.

\bibliography{iclr2027_conference}
\bibliographystyle{iclr2027_conference}


\newpage
\appendix

\section*{Appendix}
\setcounter{subsection}{0}
\renewcommand{\thesubsection}{\Alph{subsection}}

This appendix provides additional theoretical and experimental details for
HazeCDG. We first present the score-space interpretation of the haze
differential, followed by the evaluation protocol and implementation details
for sparse HazeCDG and its one-step application to DOD. We then report
additional quantitative results on URHI and Fattal, together with further
qualitative comparisons on RTTS, URHI, and Fattal.

\subsection{Score-Space Interpretation of the Haze Differential}
\label{app:haze_score_interpretation}

Section~\ref{sec:haze_differential} defines the haze differential \(\mathbf{g}_t\) in Eq.~\ref{eq:haze_differential} as the change in noise prediction produced by activating the learned degradation branch while keeping the noisy latent, timestep, and conditioning fixed. Here, we show that this differential directly corresponds to the local change in the model-estimated diffusion score induced by the degradation branch.

For an \(\epsilon\)-parameterized diffusion model, the model-estimated score at reverse step \(t\) is related to the predicted noise by
\begin{equation}
\widehat{\mathbf{s}}(\mathbf{x}_t,t)
=
-
\frac{
\epsilon(\mathbf{x}_t,t)
}{
\sigma_t
},
\label{eq:app_epsilon_score}
\end{equation}
where \(\sigma_t\) denotes the diffusion noise scale at timestep \(t\). Because \(\epsilon_D(\mathbf{x}_t,t)\) and \(\epsilon_{\mathrm{base}}(\mathbf{x}_t,t)\) in Eq.~\ref{eq:haze_differential} are evaluated at the same \(\mathbf{x}_t\) and \(t\), the same \(\sigma_t\) applies to both predictions. Their difference in score space is therefore
\begin{equation}
\begin{aligned}
    \Delta\widehat{\mathbf{s}}_t^{D}
    &=
    \widehat{\mathbf{s}}_D(\mathbf{x}_t,t)
    -
    \widehat{\mathbf{s}}_{\mathrm{base}}(\mathbf{x}_t,t) \\
    &=
    -
    \frac{
        \epsilon_D(\mathbf{x}_t,t)
        -
        \epsilon_{\mathrm{base}}(\mathbf{x}_t,t)
    }{
        \sigma_t
    }
    =
    -
    \frac{\mathbf{g}_t}{\sigma_t}.
\end{aligned}
\label{eq:app_degradation_score}
\end{equation}
Equivalently,
\(\mathbf{g}_t=-\sigma_t\Delta\widehat{\mathbf{s}}_t^{D}\).
Since the two predictions differ only by the contribution of the learned haze-generation branch, \(\Delta\widehat{\mathbf{s}}_t^{D}\) isolates the local change in the model-estimated score induced by that branch. Thus, the haze differential in Eq.~\ref{eq:haze_differential} is exactly the corresponding degradation-induced score change expressed in noise-prediction coordinates, up to the known diffusion scale \(\sigma_t\) and the sign imposed by the \(\epsilon\)-to-score parameterization. This interpretation does not treat \(\mathbf{g}_t\) as a physical haze vector; rather, it characterizes the local diffusion-prediction change learned by \(G_D\) in terms of its associated score displacement.


\subsection{Experimental Details}
\label{app:experimental_details}

\paragraph{Evaluation protocol.}
All evaluations use the official pretrained checkpoints and inference pipelines of the corresponding restoration models. For DiffDehaze~\citep{wang2025lhd}, we preserve the original 50-step spaced sampler and restoration configuration and insert HazeCDG only between the restoration-model noise prediction and the subsequent sampler update. The restoration and degradation networks remain frozen throughout inference. The original DiffDehaze text condition, ``remove dense fog,'' is retained, while degradation sensing uses the haze prompt ``hazy, foggy, misty, obscure, smoggy.'' For RTTS and Fattal, we evaluate all available images, yielding 4,322 and 31 test images, respectively. For URHI, we construct a fixed 150-image subset from the available 4,809 images by sorting the image paths and uniformly sampling without replacement with random seed 123. The same subset is used for all compared methods and HazeCDG configurations.

We also preserve the baseline preprocessing and output-resolution handling for all DiffDehaze experiments. Images whose spatial dimensions fall below the model input scale are first resized to satisfy the minimum resolution requirement, after which the spatial size is adjusted to the nearest multiple of 64 using bicubic interpolation. No zero padding is introduced, and restored outputs are resized back to the original image resolution before evaluation. All reported methods are evaluated using identical input images and the same metric implementations.

\paragraph{Sparse HazeCDG implementation.}
For DiffDehaze, we evaluate \(K\in\{5,10,25,50\}\) degradation-sensing
anchors along the 50-step reverse trajectory. For the 50-step sampler, these anchor sets are fixed and nested, \(A_5 \subset A_{10} \subset A_{25} \subset A_{50}\), ensuring that a larger sensing budget preserves all anchors used by the corresponding smaller-budget setting. At each sensing anchor, the
haze differential
\(\mathbf{g}_t=\epsilon_D-\epsilon_{\mathrm{base}}\)
is recomputed from the current restoration state. At non-anchor steps,
the degradation model and its frozen backbone are not evaluated; instead,
the most recently sensed haze differential is reused directly in
noise-prediction space according to Eq.~\ref{eq:sparse_guidance}.
The guided restoration prediction is therefore obtained as
\(\epsilon_R^{\mathrm{HazeCDG}}=\epsilon_R-2\mathbf{g}\),
where \(\mathbf{g}\) denotes the latest sensed differential.
Thus, the additional degradation-model evaluations scale with \(K\), while
the original DiffDehaze sampler remains unchanged. The \(K=50\) setting
recomputes \(\mathbf{g}_t\) at every reverse step and corresponds to the dense
formulation.

\paragraph{One-step application to DOD.}
To examine whether HazeCDG depends on the multi-step LHD sampling process, we
additionally apply it to the independently trained one-step diffusion
restorer DOD~\citep{tang2026dod}. DOD performs restoration using a single
prediction at its native timestep \(t=999\), and therefore requires only one
degradation-sensing operation (\(K=1\)). We directly query the frozen HazeGen
at the DOD latent state without re-encoding it and compute the haze
differential
\(\mathbf{g}=\epsilon_D-\epsilon_{\mathrm{base}}\).
Following the same counter-degradation formulation as
Sections~\ref{sec:haze_differential} and~\ref{sec:counter_degradation}, the
corresponding HazeCDG update in noise-prediction space is
\(-2\mathbf{g}\).

Directly applying the multi-step correction magnitude to a one-step sampler
would induce a larger scheduler-level perturbation because the correction is
propagated through a single reverse transition. We therefore match the
cumulative correction energy of the 50-step reference sampler using only the
known diffusion schedules. Let \(h_k\) denote the linearized gain from an
\(\epsilon\)-space correction at reverse step \(k\) to the final latent. We
define
\begin{equation}
    H_{50}
    =
    \left(\sum_{k=1}^{50} h_k^2\right)^{1/2},
    \qquad
    \eta_{\mathrm{DOD}}
    =
    \frac{H_{50}}{H_{\mathrm{DOD}}},
    \label{eq:app_dod_energy_matching}
\end{equation}
where \(H_{\mathrm{DOD}}\) is the corresponding gain of the one-step DOD
transition. For the SD2.1 schedule used by both models,
\(H_{50}=6.48\) and \(H_{\mathrm{DOD}}=14.61\), yielding
\(\eta_{\mathrm{DOD}}=0.443\).
The DOD prediction is therefore corrected as
\begin{equation}
    \epsilon_R^{\mathrm{HazeCDG}}
    =
    \epsilon_R
    -
    2\eta_{\mathrm{DOD}}\mathbf{g}.
    \label{eq:app_dod_hazecdg}
\end{equation}
This coefficient is determined entirely by the diffusion schedules and is
not tuned on validation data. The corrected prediction is passed to the
original DOD scheduler update, after which the released Stage-2 decoder is
used unchanged. Neither DOD nor HazeGen is retrained or adapted at test time.

\subsection{Additional Results on URHI and Fattal}
\label{app:additional_realworld_results}

The main paper reports RTTS results to keep the primary experimental
presentation compact. Here, we provide the corresponding evaluations on URHI
and Fattal for the frozen-restorer analysis in
Section~\ref{sec:frozen_restorer} and the comparison with recent real-world
dehazing methods in Section~\ref{sec:main_comparison}.

\paragraph{Effect on frozen diffusion restorers.}
Table~\ref{tab:app_frozen_restorers} extends the analysis of
Table~\ref{tab:frozen_restorers} to URHI and Fattal. For DiffDehaze, HazeCDG
consistently improves haze suppression and perceptual alignment across
different sensing budgets. As on RTTS, sparse sensing already captures most
of the benefit, while denser sensing does not yield consistent gains across
all quality criteria. This behavior supports the use of \(K=5\) as the
default configuration and indicates that frequent degradation sensing is not
necessary to exploit the learned haze differential.

The DOD results provide a complementary test of transferability. Despite its
one-step sampling process and independently trained restoration model, HazeCDG
again improves haze removal and CLIPIQA without modifying the DOD parameters.
Together with the multi-step DiffDehaze results, this suggests that the
counter-degradation cue is not tied to a particular reverse trajectory, but
can also benefit a distinct one-step diffusion restorer.

\begin{table}[t]
\centering
\setlength{\abovecaptionskip}{0.5pt}
\setlength{\belowcaptionskip}{4pt}
\caption{
Additional HazeCDG results on frozen DiffDehaze and DOD for URHI and Fattal.
\textbf{Bold} denotes the best result within each dataset and backbone.
}
\label{tab:app_frozen_restorers}

\small
\setlength{\tabcolsep}{5pt}
\renewcommand{\arraystretch}{1.03}

\begin{tabular}{llccccc}
\toprule
\multicolumn{7}{l}{\textbf{(a) DiffDehaze (CVPR 2025)}} \\
\midrule
Dataset & Setting
& FADE$\downarrow$
& Q-Align$\uparrow$
& CLIPIQA$\uparrow$
& MUSIQ$\uparrow$
& BRISQUE$\downarrow$ \\
\midrule

\multirow{5}{*}{URHI}
& Baseline
& 1.293
& 3.743
& 0.470
& \textbf{65.938}
& 24.193 \\

\cmidrule(lr){2-7}

& + HazeCDG (\(K=5\))
& \textbf{0.736}
& 3.844
& 0.552
& 65.806
& \textbf{20.141} \\

& + HazeCDG (\(K=10\))
& 0.737
& \textbf{3.854}
& \textbf{0.554}
& 65.651
& 21.296 \\

& + HazeCDG (\(K=25\))
& 0.748
& 3.848
& 0.553
& 65.468
& 21.691 \\

& + HazeCDG (\(K=50\))
& 0.747
& 3.845
& \textbf{0.554}
& 65.420
& 21.769 \\

\midrule

\multirow{5}{*}{Fattal}
& Baseline
& 0.636
& 4.006
& 0.551
& 68.419
& \textbf{21.090} \\

\cmidrule(lr){2-7}

& + HazeCDG (\(K=5\))
& \textbf{0.372}
& \textbf{4.211}
& \textbf{0.632}
& \textbf{68.770}
& 21.858 \\

& + HazeCDG (\(K=10\))
& 0.382
& 4.190
& 0.627
& 68.717
& 21.712 \\

& + HazeCDG (\(K=25\))
& 0.390
& 4.170
& 0.629
& 68.659
& 22.645 \\

& + HazeCDG (\(K=50\))
& 0.387
& 4.161
& \textbf{0.632}
& 68.588
& 23.074 \\

\midrule
\multicolumn{7}{l}{\textbf{(b) DOD (AAAI 2026)}} \\
\midrule
Dataset & Setting
& FADE$\downarrow$
& Q-Align$\uparrow$
& CLIPIQA$\uparrow$
& MUSIQ$\uparrow$
& BRISQUE$\downarrow$ \\
\midrule

\multirow{2}{*}{URHI}
& Baseline
& 1.583
& \textbf{3.304}
& 0.468
& \textbf{58.525}
& \textbf{33.925} \\

\cmidrule(lr){2-7}

& + HazeCDG (\(K=1\))
& \textbf{1.142}
& 3.263
& \textbf{0.500}
& 56.997
& 35.272 \\

\midrule

\multirow{2}{*}{Fattal}
& Baseline
& 0.488
& \textbf{4.028}
& 0.528
& \textbf{63.507}
& \textbf{22.571} \\

\cmidrule(lr){2-7}

& + HazeCDG (\(K=1\))
& \textbf{0.426}
& 3.987
& \textbf{0.532}
& 62.456
& 24.183 \\

\bottomrule
\end{tabular}
\end{table}
\begin{table}[t]
\centering
\setlength{\abovecaptionskip}{1pt}
\setlength{\belowcaptionskip}{3pt}
\caption{
Comparison with recent real-world dehazing methods on URHI and Fattal.
Best and second-best results are shown in \textbf{bold} and
\underline{underline}, respectively.
}
\label{tab:app_real_world_comparison}

\small
\setlength{\tabcolsep}{4.5pt}

\begin{tabular}{llccccc}
\toprule
Dataset & Method
& FADE$\downarrow$
& Q-Align$\uparrow$
& CLIPIQA$\uparrow$
& MUSIQ$\uparrow$
& BRISQUE$\downarrow$ \\
\midrule

\multirow{9}{*}{URHI}
& HazeFlow (ICCV'25)
& \textbf{0.625}
& 3.620
& \underline{0.505}
& 65.818
& 24.201 \\

& CoA (CVPR'25)
& 0.904
& 3.405
& 0.446
& 58.481
& 28.859 \\

& DehazeSB (ICCV'25)
& 0.811
& 3.214
& 0.430
& 64.157
& \underline{21.979} \\

& HNDiff (ECCV'26)
& \underline{0.669}
& 3.041
& 0.452
& 61.501
& 35.104 \\

& PDDA (TIP'26)
& 0.785
& 3.767
& 0.458
& 64.499
& 26.776 \\

& BiLaLoRA (CVPR'26)
& 0.812
& \underline{3.796}
& 0.467
& \textbf{65.971}
& 26.666 \\

\cmidrule(lr){2-7}

& DiffDehaze (CVPR'25)
& 1.293
& 3.743
& 0.470
& \underline{65.938}
& 24.193 \\

& DiffDehaze + DCTTA (CVPR'26)
& 1.315
& 3.748
& 0.484
& 65.933
& 23.877 \\

& \textbf{DiffDehaze + HazeCDG (Ours)}
& 0.736
& \textbf{3.844}
& \textbf{0.552}
& 65.806
& \textbf{20.141} \\

\midrule

\multirow{9}{*}{Fattal}
& HazeFlow (ICCV'25)
& \textbf{0.262}
& 4.188
& \underline{0.606}
& 68.552
& 24.420 \\

& CoA (CVPR'25)
& 0.335
& 3.870
& 0.538
& 62.799
& 28.045 \\

& DehazeSB (ICCV'25)
& 0.433
& 4.037
& 0.564
& 68.611
& 23.529 \\

& HNDiff (ECCV'26)
& 0.330
& 3.865
& 0.543
& 66.748
& 25.817 \\

& PDDA (TIP'26)
& 0.338
& 4.095
& 0.561
& \textbf{69.441}
& 26.674 \\

& BiLaLoRA (CVPR'26)
& \underline{0.301}
& \underline{4.194}
& 0.582
& 68.591
& 23.416 \\

\cmidrule(lr){2-7}

& DiffDehaze (CVPR'25)
& 0.636
& 4.006
& 0.551
& 68.419
& \underline{21.090} \\

& DiffDehaze + DCTTA (CVPR'26)
& 0.632
& 3.892
& 0.569
& 67.343
& \textbf{19.689} \\

& \textbf{DiffDehaze + HazeCDG (Ours)}
& 0.372
& \textbf{4.211}
& \textbf{0.632}
& \underline{68.770}
& 21.858 \\

\bottomrule
\end{tabular}
\end{table}
\paragraph{Comparison with recent real-world dehazing methods.}
Table~\ref{tab:app_real_world_comparison} compares HazeCDG with recent
real-world dehazing methods on URHI and Fattal. On both datasets, HazeCDG substantially improves the competitive position of the frozen DiffDehaze
backbone. Its gains are particularly consistent in perceptual alignment while
also correcting much of the residual haze inherited from the original
restorer. The relative advantage varies with the dataset, reflecting the
different balance between aggressive haze removal and generic perceptual
quality, but the overall pattern remains consistent with the RTTS results:
reusing \(G_D\) provides information that is complementary to the pretrained
restoration model.

The comparison with DCTTA~\citep{tang2026dctta} further highlights the
difference between test-time adaptation and degradation reuse. DCTTA improves individual perceptual-quality measures through test-time optimization, but its gains in haze suppression are limited or inconsistent in these comparisons. HazeCDG keeps both pretrained networks fixed and directly modifies
the diffusion prediction using the counter-degradation cue.
The observed improvements support further evaluation of HazeCDG
on other pretrained diffusion restorers to examine whether
similar improvements can be obtained.

\clearpage
\subsection{Additional Qualitative Results}
\label{app:qualitative_results}

We provide additional qualitative comparisons on RTTS, URHI, and Fattal dataset.
These examples complement the quantitative results by illustrating how
HazeCDG suppresses residual haze while preserving scene structure and
perceptual quality across diverse real-world conditions.

\begin{figure}[H]
    \centering
    \includegraphics[
        width=\linewidth,
        height=0.78\textheight,
        keepaspectratio
    ]{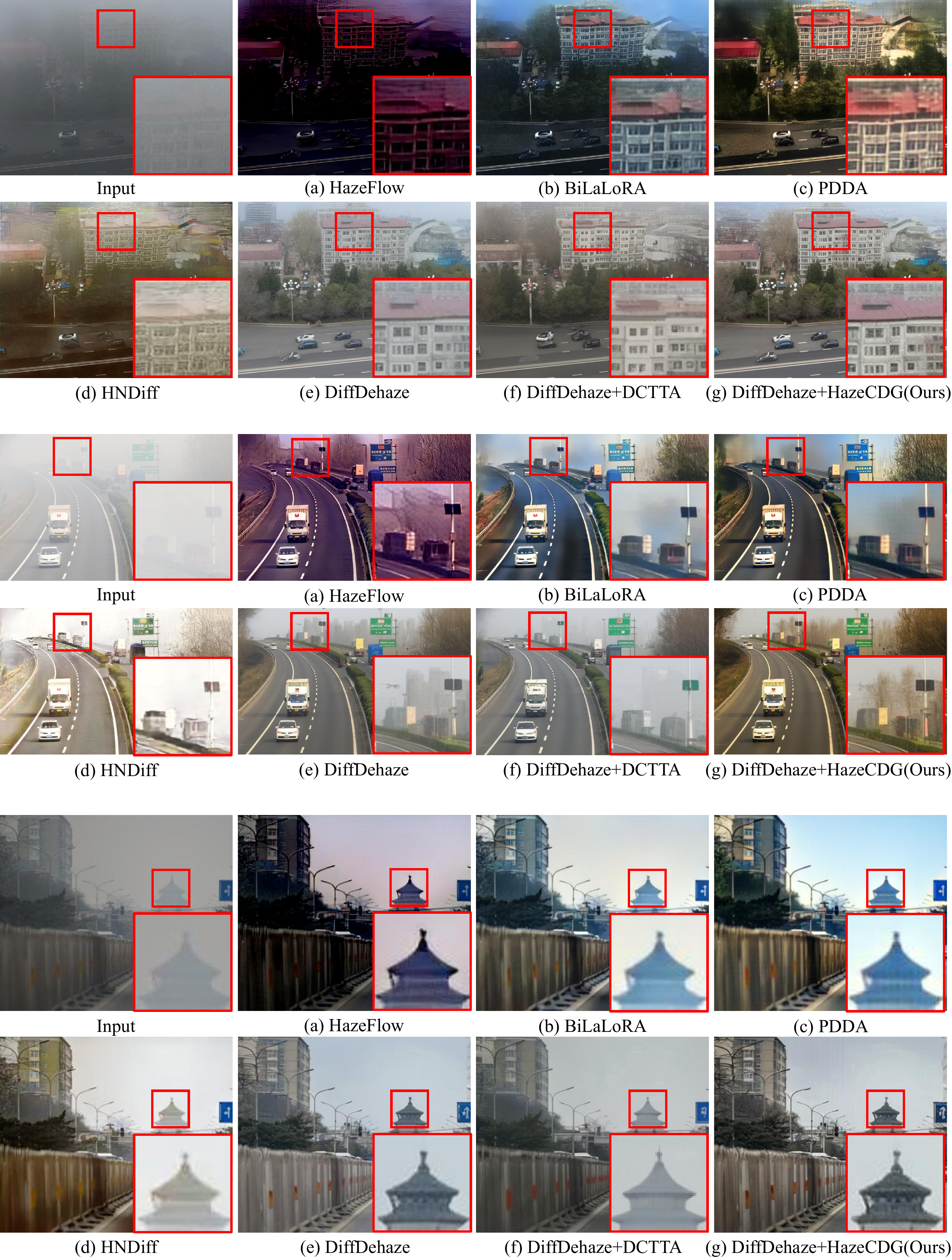}
    \caption{
        Visual comparisons on the RTTS dataset~\citep{li2019reside}.
        Red boxes indicate the regions magnified in the insets.
    }
    \label{fig:qual_rtts}
\end{figure}

\begin{figure}[!h]
\centering
\includegraphics[width=1.0\linewidth]{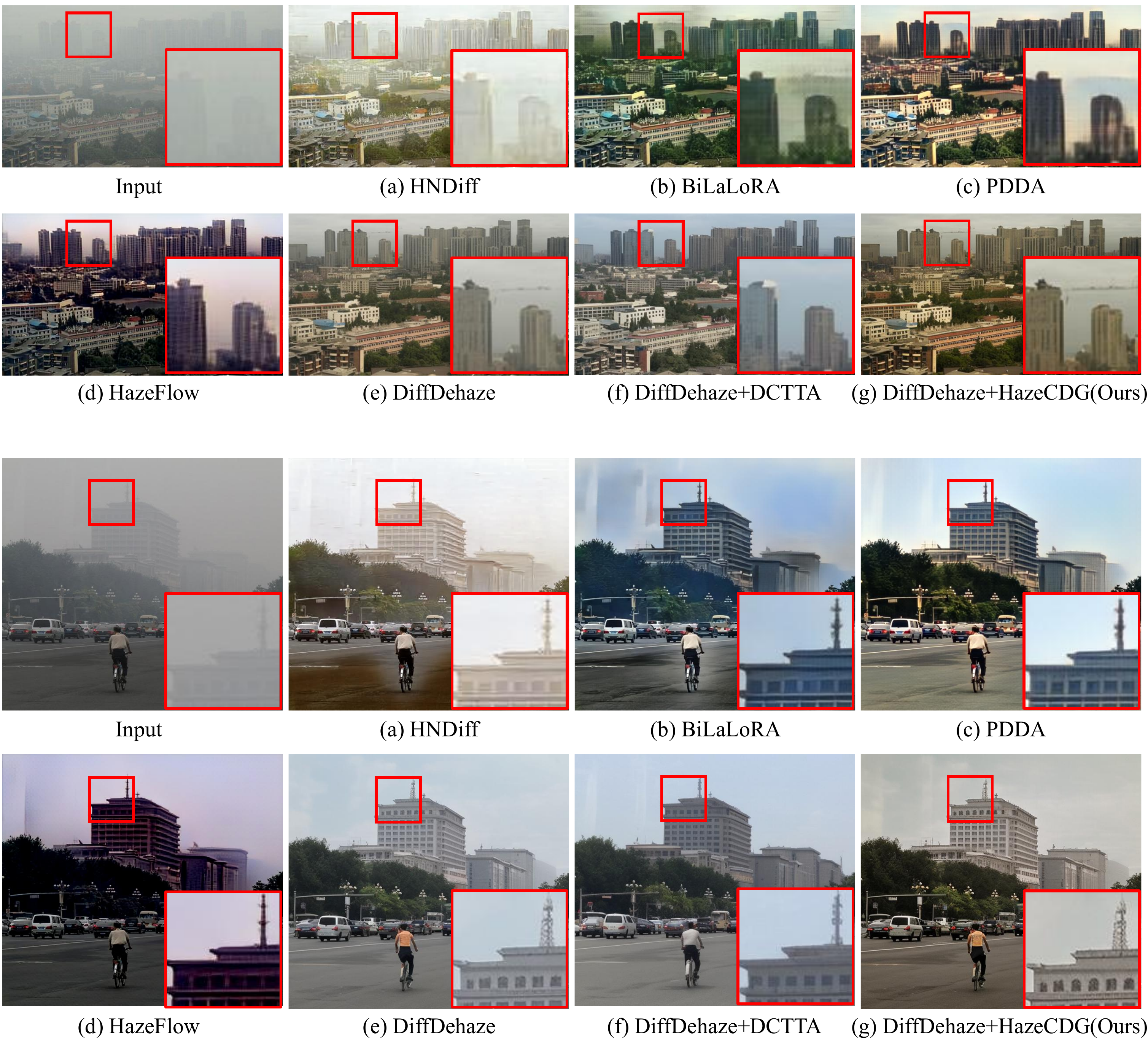}
\vspace{-14pt}
\caption{Visual comparisons on the URHI dataset. Red boxes indicate the regions magnified in the insets.}
\label{fig:qual_urhi} 

\par\smallskip

\includegraphics[width=\linewidth]{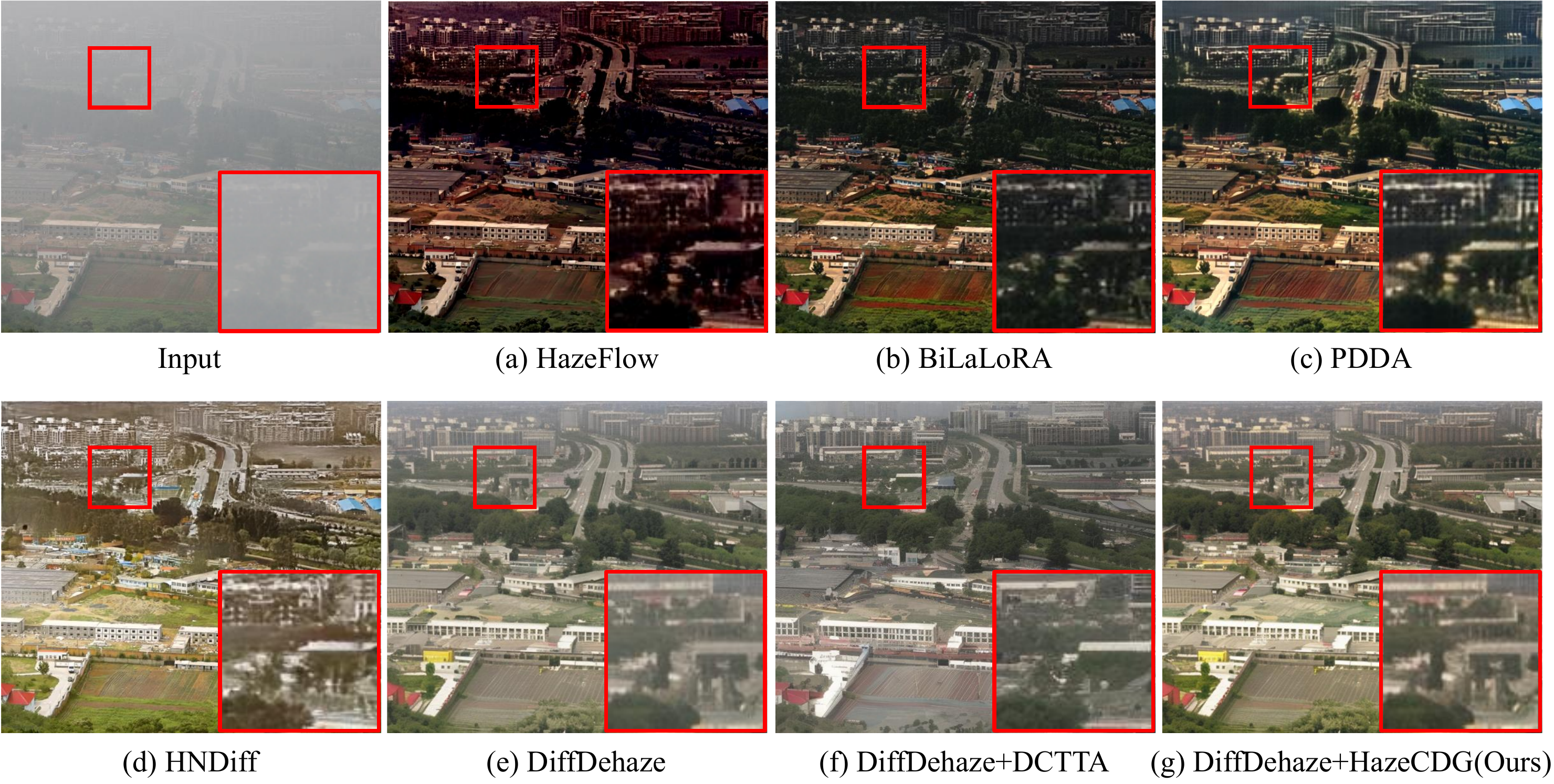}
\vspace{-14pt}
\caption{Visual comparisons on the Fattal dataset.
Red boxes indicate the regions magnified in the insets.}
\label{fig:qual_fattal}

\end{figure}

\begin{figure}[!h]
\centering

\includegraphics[width=1.0\linewidth]{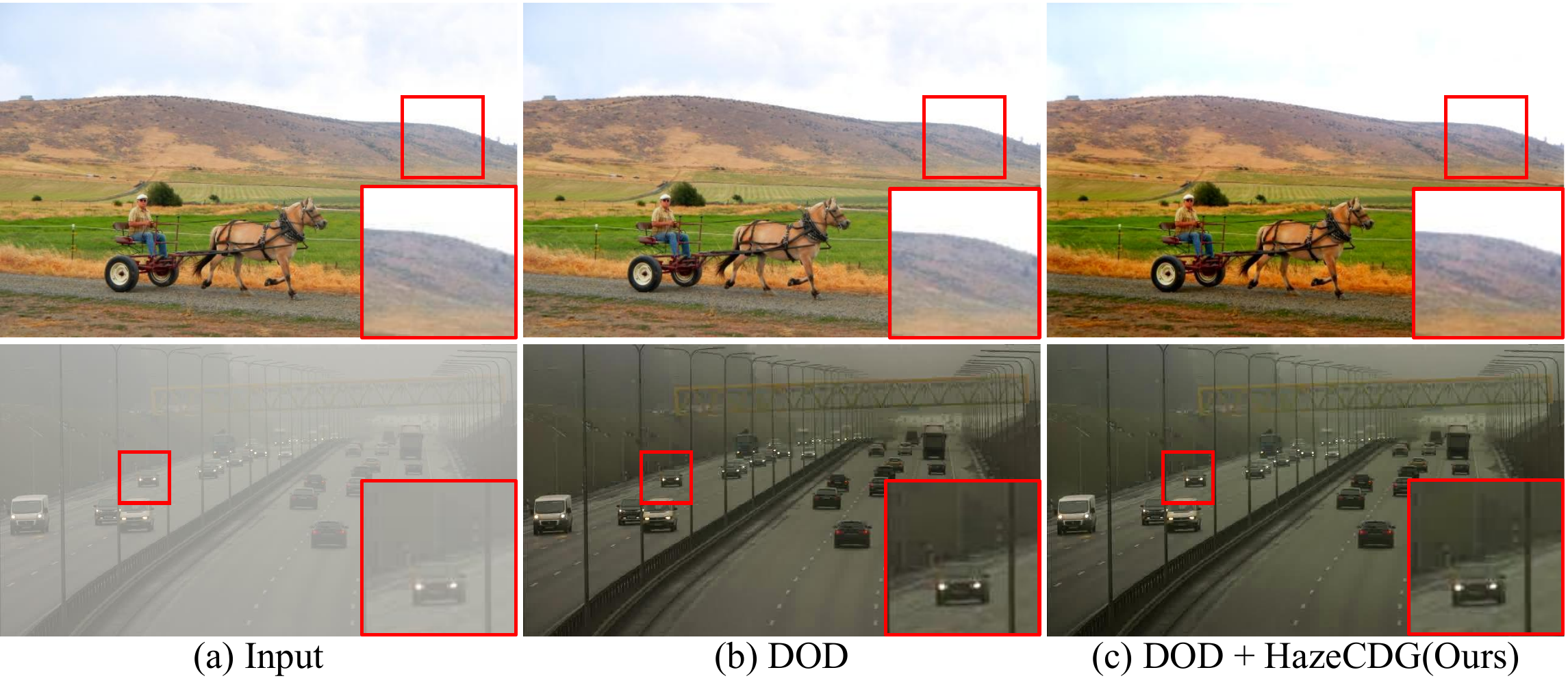}
\vspace{-14pt}
\caption{Visual comparisons of DOD with and without HazeCDG on the RTTS dataset.  Red boxes indicate the regions magnified in the insets.}
\label{fig:qual_DOD}
\end{figure}


\subsection{Full-Reference Evaluation and Degradation-Prior Adaptation}
\label{app:paired_evaluation}

Improvements in no-reference dehazing measures do not necessarily indicate how faithfully a restored image reproduces the underlying clean scene. This distinction is particularly relevant to HazeCDG, which guides restoration using learned degradation information rather than supervision from paired clean references. To examine both aspects, we evaluate HazeCDG on two paired real-haze benchmarks, O-HAZE and NH-HAZE, containing 45 and 55 hazy-clean image pairs, respectively. We reserve 20 pairs from each dataset for an additional adaptation experiment and evaluate all methods on the remaining 25 O-HAZE and 35 NH-HAZE pairs.

As shown in Table~\ref{tab:appendix_paired}, the original training-free HazeCDG consistently improves haze suppression and key perceptual-quality measures over DiffDehaze on both benchmarks. However, these improvements do not always translate into higher agreement with the paired ground truth. Indeed, our primary objective is not to optimize restoration against paired ground-truth images. HazeCDG is motivated by real-world dehazing, where corresponding clean references are generally unavailable and the gap between synthetic and real haze distributions remains a fundamental challenge. Rather than relying on paired supervision, HazeCDG reuses degradation knowledge learned from real hazy images to guide a frozen diffusion restorer at inference time. The paired evaluation therefore provides a complementary assessment of reconstruction fidelity, while distinguishing perceptually effective haze removal from accurate reproduction of the reference image.

This distinction also motivates a closer examination of the learned degradation prior itself. Since HazeCDG determines its counter-degradation direction from the pretrained HazeGen, the quality of this degradation information can influence how the restoration trajectory evolves. We therefore investigate whether refining HazeGen with limited paired supervision can improve reconstruction fidelity without changing the restoration model or the guidance formulation. Specifically, we fine-tune only HazeGen for 20 epochs using the reserved training pairs and apply the same HazeCDG procedure with the adapted degradation model. We denote this setting as HazeCDG (Adapted), in contrast to the original HazeCDG (Zero-shot), which requires no additional training.

\begin{table*}[t]
\centering
\caption{Full-reference and no-reference evaluation on paired real-haze benchmarks. HazeCDG (Adapted) fine-tunes only HazeGen using 20 training pairs per dataset. All methods are evaluated on identical held-out images. Best results within each dataset are highlighted in bold.}
\label{tab:appendix_paired}
\small
\setlength{\tabcolsep}{4pt}
\renewcommand{\arraystretch}{1.10}
\resizebox{\textwidth}{!}{%
\begin{tabular}{@{}llcccccccc@{}}
\toprule
 & & \multicolumn{3}{c}{Full-reference}
   & \multicolumn{5}{c}{No-reference} \\
\cmidrule(lr){3-5}
\cmidrule(l){6-10}
Dataset & Method
& PSNR$\uparrow$ & SSIM$\uparrow$ & LPIPS$\downarrow$
& FADE$\downarrow$ & Q-Align$\uparrow$
& CLIPIQA$\uparrow$ & MUSIQ$\uparrow$ & BRISQUE$\downarrow$ \\
\midrule
O-HAZE (25)
& DiffDehaze
& 16.55 & \textbf{0.484} & 0.390
& 1.72 & 3.49 & 0.438 & 24.21 & \textbf{56.11} \\
& HazeCDG (Zero-shot)
& 15.87 & 0.470 & 0.397
& 1.25 & 3.78 & \textbf{0.472} & 24.51 & 56.64 \\
& HazeCDG (Adapted)
& \textbf{16.73} & 0.480 & \textbf{0.388}
& \textbf{1.20} & \textbf{3.87} & 0.469 & \textbf{25.26} & 56.82 \\
\midrule
NH-HAZE (35)
& DiffDehaze
& \textbf{14.27} & \textbf{0.299} & 0.491
& 1.22 & 3.38 & 0.424 & 52.04 & 36.22 \\
& HazeCDG (Zero-shot)
& 13.98 & 0.297 & 0.478
& \textbf{0.85} & 3.61 & 0.498
& \textbf{53.30} & \textbf{33.69} \\
& HazeCDG (Adapted)
& 14.15 & 0.297 & \textbf{0.470}
& 0.86 & \textbf{3.65} & \textbf{0.499}
& 53.25 & 34.37 \\
\bottomrule
\end{tabular}%
}
\end{table*}

\begin{figure*}[t]
\centering
\includegraphics[
    width=\textwidth,
    height=0.38\textheight,
    keepaspectratio
]{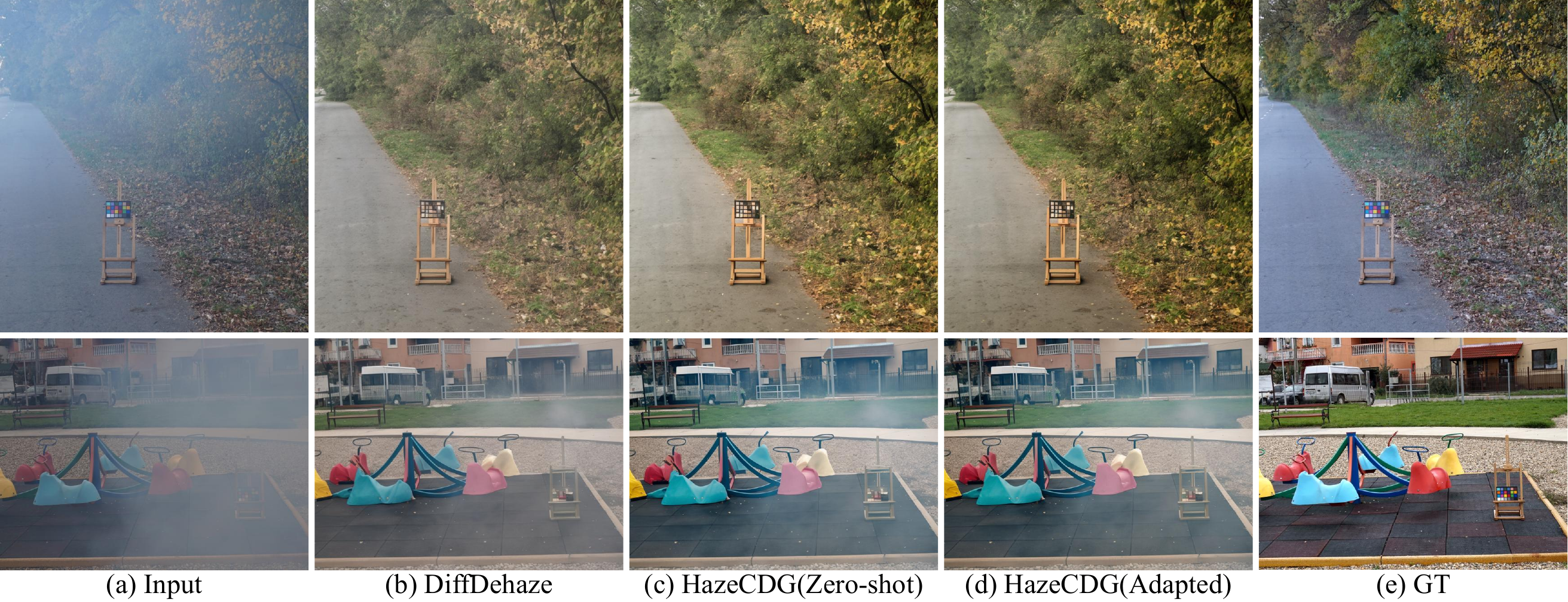}
\caption{Qualitative comparisons on held-out paired real-haze images. From left to right: hazy input, DiffDehaze, HazeCDG (Zero-shot), HazeCDG (Adapted), and ground truth. The comparisons illustrate improved visibility with HazeCDG and the additional refinement obtained by adapting the learned degradation prior.}
\label{fig:appendix_paired}
\end{figure*}

The results show that adapting the degradation model improves reconstruction fidelity over the zero-shot setting while preserving the benefits of haze suppression. In particular, the adapted variant improves PSNR and LPIPS on both benchmarks and outperforms DiffDehaze on the majority of evaluated metrics. The qualitative comparisons in Fig.~\ref{fig:appendix_paired} further complement these findings, showing improved scene visibility and largely preserved visual structures, with additional refinement in the adapted results. Importantly, these improvements are obtained by updating only the degradation model, while the restoration network and counter-degradation guidance remain unchanged. This provides further evidence that the learned degradation prior plays a meaningful role in guiding restoration and that refining this prior can improve fidelity without retraining the restorer. The adapted setting thus illustrates an additional benefit of HazeCDG when limited supervision is available, while the original method retains its fully training-free operation.

\subsection{Analysis of Counter-Degradation Strength}
\label{app:guidance_strength}

The factor of two in HazeCDG is determined by the counter-degradation formulation rather than selected as an empirical guidance strength. Recall that the learned haze differential is defined as $g_t=\epsilon_D-\epsilon_{\mathrm{base}}$, representing the displacement introduced by the degradation model relative to the frozen backbone prediction. Our objective is not merely to suppress this displacement, but to construct its counter-degradation counterpart by reversing its direction while preserving its magnitude. This yields $\epsilon_C=\epsilon_{\mathrm{base}}-g_t$, which is symmetric to $\epsilon_D=\epsilon_{\mathrm{base}}+g_t$ around $\epsilon_{\mathrm{base}}$. The displacement from the learned degradation prediction to its counter-degradation counterpart is therefore exactly $-2g_t$. Applying the same displacement to the restoration prediction gives $\epsilon_R'=\epsilon_R-2g_t$. Thus, the coefficient is a direct consequence of the proposed symmetric counter-degradation construction, not a user-specified parameter or a value optimized on evaluation data.

To further understand the effect of guidance strength, we consider the generalized update $\epsilon_R'=\epsilon_R-\alpha g_t$ and evaluate different values of $\alpha$ on RTTS under identical sampling conditions ($K=5$, 50 steps). As shown in Table~\ref{tab:appendix_alpha}, the learned haze differential provides effective guidance across a range of strengths, with progressively stronger corrections generally improving haze suppression. However, stronger guidance does not necessarily produce better perceptual restoration. Although larger values can further improve certain haze-related metrics, other perceptual measures exhibit different trends, indicating that increasingly aggressive haze removal does not uniformly benefit image quality.

\begin{table}[t]
\centering
\caption{Effect of guidance strength $\alpha$ on RTTS dataset,
using $K=5$ and 50 sampling steps. The proposed $\alpha=2$ follows
from the symmetric counter-degradation formulation rather than
empirical tuning.}
\label{tab:appendix_alpha}
\vspace{4pt}

\footnotesize 
\setlength{\tabcolsep}{3.5pt}
\renewcommand{\arraystretch}{1.08}
\begin{tabular*}{0.90\columnwidth}{@{\extracolsep{\fill}}lccccc@{}}
\toprule
{\small $\alpha$}
& {\small FADE$\downarrow$}
& {\small Q-Align$\uparrow$}
& {\small CLIPIQA$\uparrow$}
& {\small MUSIQ$\uparrow$}
& {\small BRISQUE$\downarrow$} \\
\midrule
0 (Baseline) & 1.135 & 3.592 & 0.416 & 64.609 & 24.290 \\
0.5          & 0.995 & 3.639 & 0.438 & 64.996 & 23.350 \\
1.0          & 0.855 & 3.672 & 0.460 & \textbf{65.124} & 22.377 \\
1.5          & 0.721 & 3.690 & 0.484 & 64.977 & 21.462 \\
2.0 (Ours)   & 0.597 & \textbf{3.691} & 0.505 & 64.589 & 20.758 \\
2.5          & \textbf{0.491} & 3.673 & \textbf{0.523} & 64.003 & \textbf{20.418} \\
\bottomrule
\end{tabular*}
\end{table}

\begin{figure*}[t]
\centering
\includegraphics[
    width=\textwidth,
    height=0.40\textheight,
    keepaspectratio
]{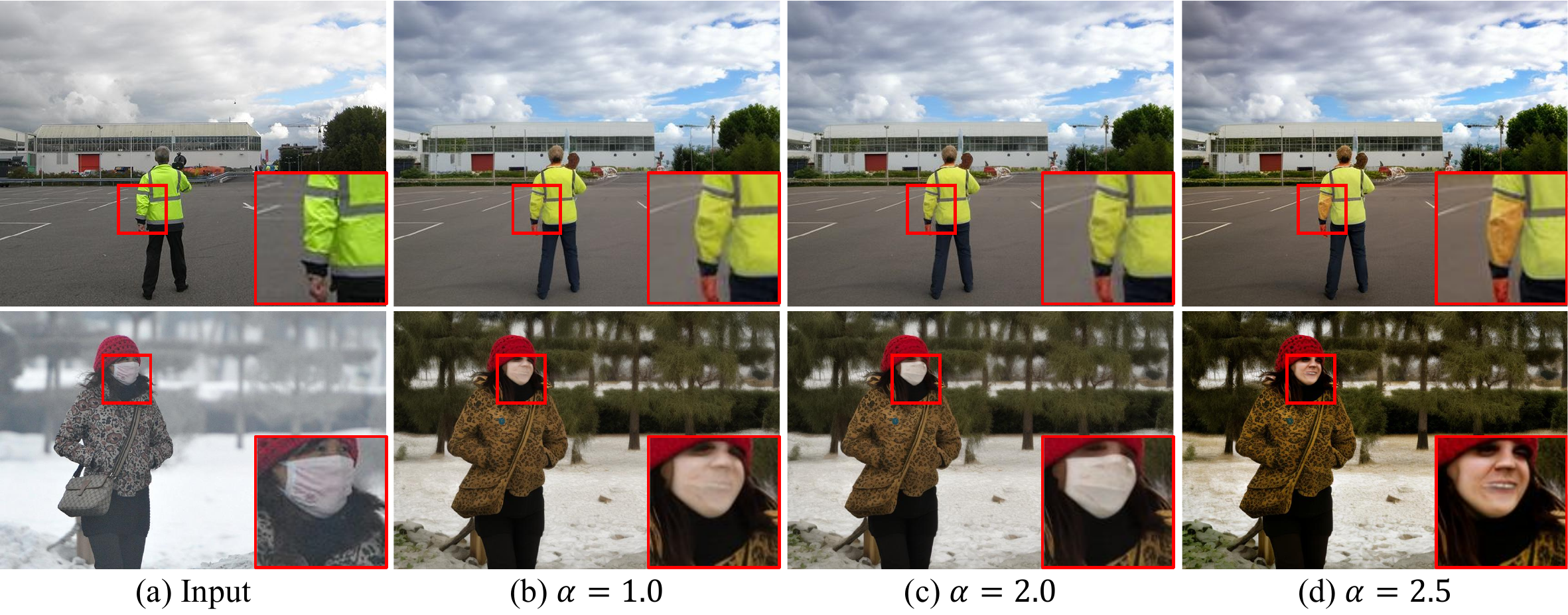}
\caption{Qualitative analysis of guidance strength on RTTS dataset. Increasing $\alpha$ generally strengthens haze removal, but excessive guidance ($\alpha=2.5$) can introduce visible content alterations, including changes in clothing color and facial appearance. The proposed $\alpha=2$ follows the symmetric counter-degradation construction without requiring guidance-strength tuning.}
\label{fig:appendix_alpha}
\end{figure*}

This distinction becomes more apparent in the qualitative comparisons of Fig.~\ref{fig:appendix_alpha}. While increasing $\alpha$ can produce stronger haze removal, excessive guidance may also alter image content. In particular, the results with $\alpha=2.5$ exhibit noticeable color changes in clothing and alterations to facial appearance, including the disappearance of a face covering. These examples illustrate that improvements in haze-focused metrics can accompany undesirable changes to scene content. Consequently, selecting $\alpha$ solely to maximize haze suppression may encourage overly aggressive restoration rather than faithful recovery of the observed scene.

Taken together, these results clarify the role of the coefficient in HazeCDG. The effectiveness of different guidance strengths supports the usefulness of the learned haze differential, while the visual artifacts under excessive guidance highlight the limitations of simply increasing its magnitude. Rather than searching for the strongest possible correction, HazeCDG adopts the geometrically defined counter-degradation displacement, yielding $\alpha=2$ without introducing an additional guidance-strength hyperparameter.

\subsection{Restoration-Model Ablation: Transfer to CoDehaze}
\label{app:restorer_ablation}

Although HazeCDG is originally developed with DiffDehaze, its counter-degradation guidance is obtained from a separately learned degradation model rather than from the restoration model itself. This raises an important question of whether the learned degradation information is specific to the original restorer or can also benefit other independently trained diffusion restoration models. To investigate this, we conduct an additional restoration-model ablation using CoDehaze~\cite{cheng2026codehaze}, a diffusion-based dehazing model trained independently of DiffDehaze. Specifically, we replace the original DiffDehaze restorer with pretrained CoDehaze while retaining the same frozen HazeGen for degradation sensing. The counter-degradation update, $\epsilon_R-2g_t$, is applied without modification, retraining, or additional parameter tuning. Both CoDehaze variants are evaluated on RTTS under identical sampling conditions ($K=5$, 50 steps).

\begin{table}[t]
\centering
\caption{Restoration-model ablation on RTTS dataset. HazeCDG is
directly applied to the independently trained CoDehaze restorer without
retraining or modifying the guidance formulation. Best results are
highlighted in bold.}
\label{tab:appendix_codehaze}
\vspace{4pt}

\footnotesize
\setlength{\tabcolsep}{4pt}
\renewcommand{\arraystretch}{1.10}
\begin{tabular*}{0.94\columnwidth}{@{\extracolsep{\fill}}lccccc@{}}
\toprule
{\small Method}
& {\small FADE$\downarrow$}
& {\small Q-Align$\uparrow$}
& {\small CLIPIQA$\uparrow$}
& {\small MUSIQ$\uparrow$}
& {\small BRISQUE$\downarrow$} \\
\midrule
{\small CoDehaze}
& 1.139 & 3.667 & 0.519 & \textbf{68.754} & 22.033 \\
{\small CoDehaze + HazeCDG}
& \textbf{0.472} & \textbf{3.795} & \textbf{0.602}
& 68.377 & \textbf{18.719} \\
\bottomrule
\end{tabular*}
\end{table}

\begin{figure*}[t]
\centering
\includegraphics[
    width=\textwidth,
    height=0.40\textheight,
    keepaspectratio
]{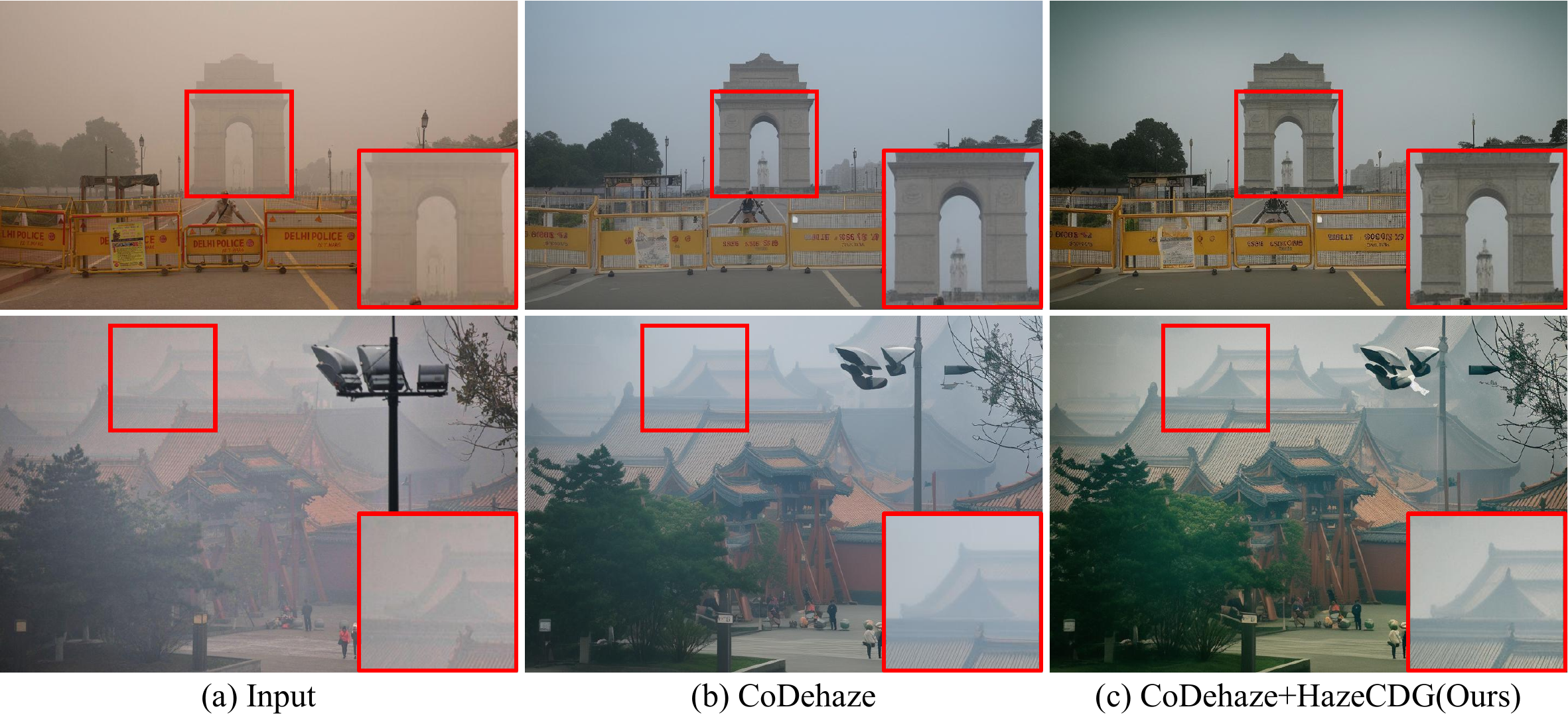}
\caption{Qualitative comparison on RTTS dataset using an independently trained diffusion restorer. From left to right: hazy input, CoDehaze, and CoDehaze with HazeCDG. The proposed guidance further reduces residual haze and improves the visibility of distant scene structures without additional training.}
\label{fig:appendix_codehaze}
\end{figure*}

As shown in Table~\ref{tab:appendix_codehaze}, incorporating HazeCDG into CoDehaze substantially improves haze suppression and key perceptual-quality measures over the original CoDehaze baseline. The qualitative comparisons in Fig.~\ref{fig:appendix_codehaze} further illustrate these improvements, with reduced residual haze and clearer distant structures, particularly around architectural boundaries and rooftops. Notably, these gains are achieved without adapting the degradation model to CoDehaze or modifying CoDehaze's pretrained restoration weights. This indicates that the learned haze differential provides useful restoration guidance beyond the model for which HazeCDG was originally developed.

These findings provide evidence that HazeCDG is not restricted to the original DiffDehaze restoration model. By reusing the same learned degradation prior and counter-degradation formulation, HazeCDG can also improve a separately trained diffusion restorer within a compatible latent diffusion framework. This supports the broader applicability of degradation-based guidance as a complementary mechanism for existing diffusion restoration models.

\subsection{Effectiveness of Learned Degradation Information}
\label{app:degradation_information}

A central motivation of HazeCDG is to reuse degradation knowledge learned by a pretrained haze-generation model to guide image restoration. However, a pretrained diffusion backbone can also represent haze-related information through text conditioning, raising the question of whether an explicitly learned degradation model provides additional benefits beyond such general text-conditioned knowledge. To investigate this, we compare HazeCDG with an alternative guidance strategy that constructs a haze-related direction directly from the frozen diffusion backbone, without using the learned HazeGen branch. Specifically, we compute the difference between the noise predictions conditioned on haze-related and neutral text prompts, $d_t^{\mathrm{text}}=\epsilon_{\mathrm{haze}}-\epsilon_{\mathrm{neutral}}$, and apply the update $\epsilon_R'=\epsilon_R-d_t^{\mathrm{text}}$ without additional scaling or normalization. In contrast, HazeCDG uses the learned degradation differential $g_t=\epsilon_D-\epsilon_{\mathrm{base}}$ and the counter-degradation update $\epsilon_R'=\epsilon_R-2g_t$. Both methods are evaluated on RTTS under the same sampling schedule ($K=5$, 50 steps).

\begin{table}[t]
\centering
\caption{Comparison of degradation guidance signals on RTTS (4,322 images). Text-Conditioned Guidance uses the prediction difference between haze-related and neutral text conditions, whereas HazeCDG uses the learned degradation differential from HazeGen.}
\label{tab:appendix_degradation_information}
\small
\setlength{\tabcolsep}{3.5pt}
\renewcommand{\arraystretch}{1.10}
\resizebox{\columnwidth}{!}{%
\begin{tabular}{@{}lccccc@{}}
\toprule
Method
& FADE$\downarrow$
& Q-Align$\uparrow$
& CLIPIQA$\uparrow$
& MUSIQ$\uparrow$
& BRISQUE$\downarrow$ \\
\midrule
DiffDehaze
& 1.135 & 3.592 & 0.416 & 64.609 & 24.290 \\
Text-Conditioned Guidance
& 0.990 & 3.672 & 0.434 & \textbf{65.467} & 23.793 \\
HazeCDG (Ours)
& \textbf{0.597} & \textbf{3.691} & \textbf{0.505}
& 64.589 & \textbf{20.758} \\
\bottomrule
\end{tabular}%
}
\end{table}

\begin{figure*}[t]
\centering
\includegraphics[
    width=\textwidth,
    height=0.40\textheight,
    keepaspectratio
]{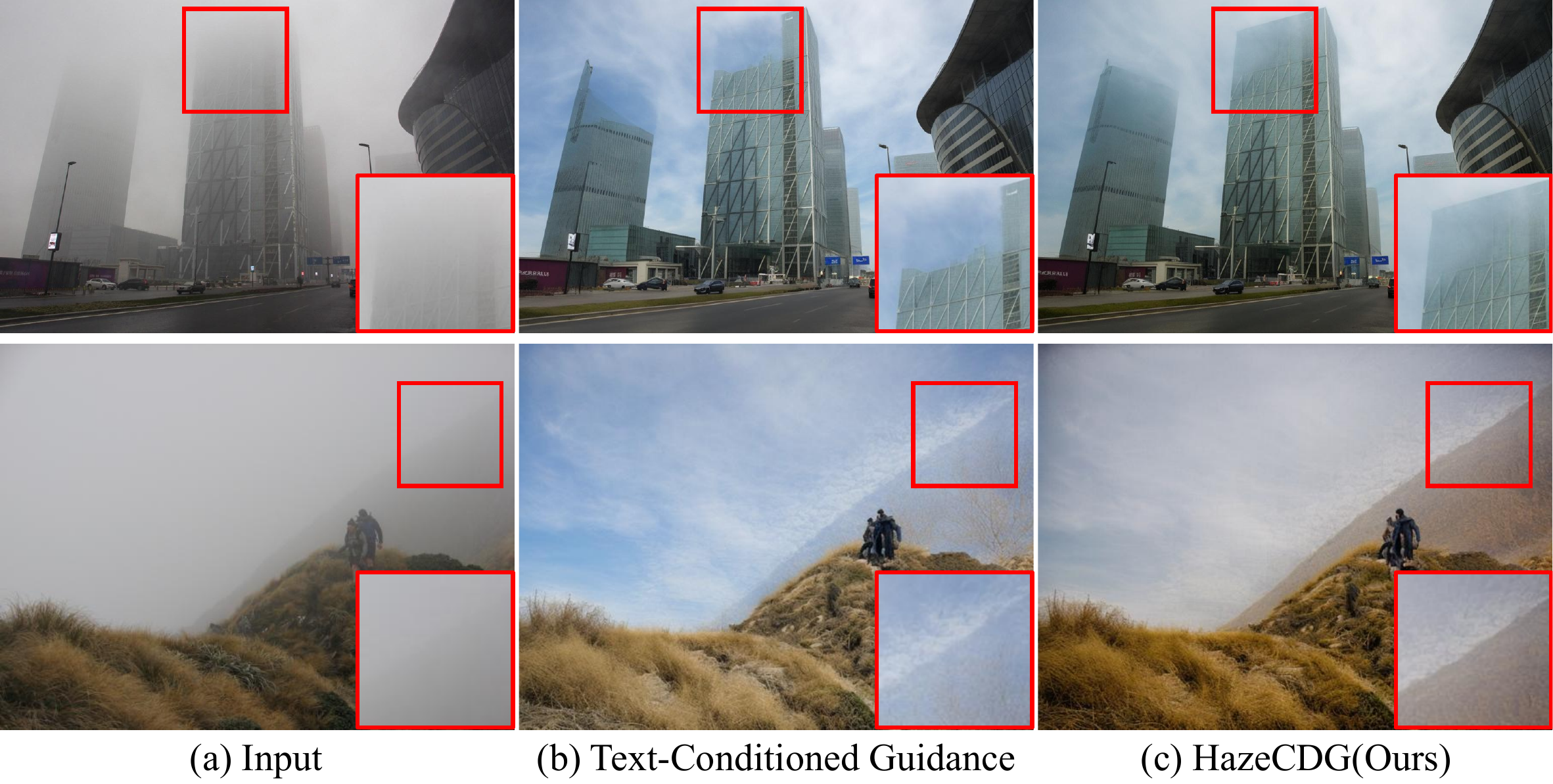}
\caption{Qualitative comparison of guidance signals on RTTS. From left to right: hazy input, Text-Conditioned Guidance, and HazeCDG. While text-conditioned guidance improves visibility, the learned degradation differential used by HazeCDG further suppresses residual haze and enhances the visibility of distant scene structures.}
\label{fig:appendix_degradation_information}
\end{figure*}

As shown in Table~\ref{tab:appendix_degradation_information}, text-conditioned guidance already improves haze suppression and several perceptual-quality measures over the original DiffDehaze, indicating that the pretrained diffusion backbone contains useful haze-related information. Nevertheless, HazeCDG achieves substantially stronger haze suppression and more consistent improvements across the evaluated perceptual measures. The qualitative comparisons in Fig.~\ref{fig:appendix_degradation_information} further illustrate this difference, showing that the learned degradation differential more effectively reduces residual haze and reveals distant scene structures. Importantly, both approaches exploit information available from pretrained diffusion models, but HazeCDG explicitly incorporates the degradation characteristics learned by HazeGen rather than relying solely on text-conditioned prediction differences. These findings provide additional evidence that the learned degradation model contributes useful information beyond general text conditioning, supporting the central premise of reusing learned degradation knowledge for diffusion restoration.

\end{document}